\documentclass{article}
\PassOptionsToPackage{numbers,sort&compress}{natbib}
\PassOptionsToPackage{hyphens}{url}
\usepackage[eandd,final]{neurips_2026}
\usepackage[utf8]{inputenc}
\usepackage[T1]{fontenc}
\usepackage{amsmath,amssymb,graphicx,booktabs,longtable,array,calc}
\usepackage{xcolor,microtype,url}
\usepackage[unicode,colorlinks=true,linkcolor=linkteal,citecolor=linkteal,urlcolor=linkteal]{hyperref}
\usepackage{upquote,listings,needspace,newunicodechar,ragged2e}
\definecolor{linkteal}{HTML}{286B63}
\definecolor{codebg}{HTML}{F6F8F8}
\definecolor{codeborder}{HTML}{D9E2E0}
\definecolor{codecomment}{HTML}{657871}
\providecommand{\tightlist}{\setlength{\itemsep}{0pt}\setlength{\parskip}{0pt}}
\providecommand{\pandocbounded}[1]{\begingroup\setbox0=\hbox{#1}\ifdim\wd0>\linewidth\resizebox{\linewidth}{!}{\box0}\else\box0\fi\endgroup}
\newunicodechar{π}{\ensuremath{\pi}}
\newunicodechar{✓}{\ensuremath{\checkmark}}
\newunicodechar{✗}{\ensuremath{\times}}
\newunicodechar{≥}{\ensuremath{\geq}}
\newunicodechar{→}{\ensuremath{\rightarrow}}
\newunicodechar{↑}{\ensuremath{\uparrow}}
\newunicodechar{↓}{\ensuremath{\downarrow}}
\newunicodechar{≈}{\ensuremath{\approx}}
\newunicodechar{×}{\ensuremath{\times}}
\newunicodechar{≤}{\ensuremath{\leq}}
\newunicodechar{—}{\textemdash}
\newunicodechar{–}{\textendash}
\newunicodechar{¹}{\textsuperscript{1}}
\newunicodechar{²}{\textsuperscript{2}}
\newunicodechar{³}{\textsuperscript{3}}
\newunicodechar{⁴}{\textsuperscript{4}}
\newunicodechar{⁵}{\textsuperscript{5}}
\newunicodechar{⁶}{\textsuperscript{6}}
\newunicodechar{⁷}{\textsuperscript{7}}
\newunicodechar{⁸}{\textsuperscript{8}}
\newunicodechar{⁹}{\textsuperscript{9}}
\newunicodechar{⁰}{\textsuperscript{0}}
\title{CounterStrike-25K: A Large, Multi-View Gameplay Dataset for Multi-Agent Imitation Learning \& Shared World Modeling}
\author{\textbf{Anirudhh Ramesh}\\ \emph{anirudhh.ramesh@gmail.com}\\ ETH Zürich\thanks{Work completed while a student at ETH Zürich.}}
\begin{document}
\maketitle
\begin{abstract}
Action and world models are predominantly trained on single-view data, yet real environments involve multiple agents who cooperate and compete. Modeling these interactions requires synchronized observations: an action that changes the shared environment should be reflected consistently across viewpoints. Existing data collection approaches present challenges. Internet videos are difficult to synchronize, recording human participants is hard to scale, and scripted bots do not capture human behavior. We introduce CounterStrike-25K, a dataset of \textasciitilde25,000 player-view hours of professional Counter-Strike 2 gameplay across \textasciitilde7,000 matches and \textasciitilde130,000 rounds. The dataset includes \textasciitilde1,250 hours of synchronized gameplay with all ten first-person views available simultaneously (\textasciitilde3,250 hours with at least two views), paired with audio, replay-derived controls, game state and events, plus player and weapon segmentation masks, camera parameters and bounding boxes, as well as ground-truth depth and 3D poses for selected subsets. We release the dataset and its rendering pipeline to support multi-agent imitation learning and shared-world modeling.
\end{abstract}
\section{Introduction}\label{sec:introduction}

Recent progress in robot learning has driven growing interest in action models and world models. Large-scale demonstrations and video data have been key to these advances, including π0 \citep{pi0}, π0.5 \citep{pi05}, DreamZero \citep{dreamzero} and V-JEPA 2 \citep{vjepa2}.

Given the cost and challenges of collecting human teleoperation data, video games provide an accessible setting for exploring model architectures, learning behavior and evaluating generalization. Works such as World Models \citep{worldmodels}, Dreamer \citep{dreamer} and VPT \citep{vpt} demonstrate their value for studying action learning and world modeling.

Gameplay datasets are typically collected through three approaches: extracting or estimating actions from internet videos, recording scripted bot gameplay, or recording human participants. VPT estimates actions using an inverse dynamics model, while NitroGen \citep{nitrogen} extracts controls from visible gamepad overlays. Solaris \citep{solaris} collects scripted multiplayer gameplay, while MultiWorld \citep{multiworld} records human players.

Real-world environments, however, involve multiple agents who cooperate and compete. Modeling these interactions requires consistent predictions across viewpoints: a change in the shared environment should be reflected in every view where it is observable.

Where can we find synchronized, multi-view data to train and evaluate such models? Internet videos are difficult to synchronize. Scripted bots are scalable but do not capture the full range of human behavior. Recording human participants requires additional collection and filtering; MultiWorld, for example, retains 100 hours from 500 hours of recorded gameplay after filtering.

Counter-Strike 2 is a 3D, five-versus-five tactical shooter. One team defends bomb sites while the other attempts to plant and detonate a bomb. Players navigate under partial observability, aim precisely and coordinate with teammates while competing against opponents. Gameplay combines rapid reactions with tactical decisions within rounds and resource management across a match.

Using publicly available replay files, commonly called demos (.dem files), from professional tournaments, we can re-render gameplay from all ten players' perspectives, together with audio, replay-derived controls, game state and events.

We provide \textasciitilde25,000 hours of player-view gameplay across 8 maps, from \textasciitilde7,000 matches and \textasciitilde130,000 rounds. This includes \textasciitilde1,250 hours with all ten player viewpoints available simultaneously and \textasciitilde3,250 hours with at least two player viewpoints. Individual clips end shortly after player death, so this overlap is shorter than the complete round timelines.

The release includes:

\begin{itemize}
\tightlist
\item
  \textbf{CounterStrike-0.1K:} A \textasciitilde100-hour subset across 8 maps with ground-truth depth, player and weapon segmentation masks, cameras and 3D poses, for research requiring depth.
\item
  \textbf{CounterStrike-1K:} A \textasciitilde1,000-hour subset across 8 maps with player and weapon segmentation masks, cameras and 3D poses, recommended for initial experimentation.
\item
  \textbf{CounterStrike-10K:} A \textasciitilde10,000-hour subset from a single map with player and weapon segmentation masks and cameras, enabling research into scaling multi-agent imitation learning.
\item
  \textbf{CounterStrike-25K:} The full \textasciitilde25,000-hour dataset, extending the single-map collection with approximately 15,000 hours across 7 additional maps, enabling research into scaling and generalization.
\end{itemize}

We additionally provide source replay links, data loaders, and rendering and quality-assurance code, so researchers can reproduce the collection or render other replay files.

To the best of our knowledge, CounterStrike-25K is the largest publicly available synchronized multi-view dataset of human gameplay, and one of the largest gameplay datasets with action annotations. We hope it provides a foundation for scaling multi-agent imitation learning and studying how agents' actions affect a shared world across multiple perspectives.

\section{Related works}\label{sec:related-works}

\subsection{Large-scale gameplay datasets}\label{sec:large-scale-gameplay-datasets}

There have been many large-scale video game dataset releases. Baker et al.~(2022) \citep{vpt} filter approximately 270,000 hours of Minecraft video down to 70,000 hours, then annotate it using an inverse dynamics model (IDM) trained on approximately 2,000 hours of contractor gameplay. Magne et al.~(2026) \citep{nitrogen} instead extract controls from visible gamepad overlays, producing NitroGen's 40,000 hours of gameplay across more than 1,000 games.

Other datasets record controls directly. MineRL \citep{minerl} captures Minecraft gameplay with actions and game state, while OpenP2P \citep{p2p} provides over 8,300 hours of recorded gameplay across more than 40 games. GameHorizon \citep{manual-25} collects 5,000 hours across 21 games, adding instructions describing short actions, intermediate goals and longer strategies. Larger video collections include MineDojo \citep{minedojo}, with approximately 300,000 hours of narrated Minecraft videos, and OGameData \citep{ogamedata}, with over 4,000 hours of captioned game footage.

These datasets provide valuable gameplay demonstrations and visual diversity, but are primarily organized as individual video streams. Our dataset instead provides synchronized views from all ten players in a professional match, together with audio, replay-derived controls, game state and events. This enables research into how players' actions affect a shared environment across different viewpoints, without estimating controls from video.

\begin{table}[htbp]\centering\small
\caption{Gameplay dataset scale and modalities. Hours use source conventions. NitroGen reports training-corpus hours; GameHorizon releases 5.29 video hours (0.70 annotated); OGameData's ≈2,950 hours include repeated intervals.}\label{tab:gameplay-dataset-scale-and-modalities-hours-use-source-conventions-nitrogen-reports-training-corpus-hours-gamehorizon-releases-5-29-video-hours-0-70-annotated-ogamedata-s-2-950-hours-include-repeated-intervals}
\setlength{\tabcolsep}{3pt}\renewcommand{\arraystretch}{1.08}
\begin{tabular}{@{}>{\RaggedRight\arraybackslash}p{\dimexpr0.22987\linewidth-6.89618pt\relax}>{\RaggedRight\arraybackslash}p{\dimexpr0.12404\linewidth-3.72127pt\relax}>{\RaggedRight\arraybackslash}p{\dimexpr0.11722\linewidth-3.51665pt\relax}>{\RaggedRight\arraybackslash}p{\dimexpr0.16145\linewidth-4.84340pt\relax}>{\RaggedRight\arraybackslash}p{\dimexpr0.08738\linewidth-2.62142pt\relax}>{\RaggedRight\arraybackslash}p{\dimexpr0.28004\linewidth-8.40108pt\relax}@{}}
\toprule
Dataset & Release year & Total hours & Synced player POVs & Video & Other modalities \\
\midrule
MineDojo & 2022 & ≈300,000 & 1 & ✗ & Links, metadata \\
Minecraft VPT --- contractor data & 2022 & ≈2,950 & 1 & ✓ & Actions, state \\
NitroGen & 2025 & 40,000 & 1 & ✗ & Links, action annotations \\
OpenP2P & 2026 & 8,300+ & 1 & ✓ & Actions, text \\
GameHorizon & 2026 & 5,000 & 1 & Samples & Actions, instructions (full dataset unreleased) \\
OGameData & 2025 & ≈2,950 & 1 & ✗ & Links, captions \\
MineRL-v0 & 2019 & 500+ & 1 & ✓ & Actions, state \\
Counter\allowbreak{}Strike-25K & 2026 & \textasciitilde25,000 & 10 & ✓ & Audio, actions, states, events, cameras, masks; depth and poses on subsets \\
\bottomrule
\end{tabular}
\end{table}

\subsection{Synchronized Multiplayer Datasets}\label{sec:synchronized-multiplayer-datasets}

In recent years, there have been more works on synchronized multi-view gameplay datasets. Solaris (Savva et al., 2026) \citep{solaris} uses scripted Minecraft bots to collect approximately 88 hours of synchronized, two-player gameplay. Earlier, MultiVerse \citep{manual-9} collected two-player Gran Turismo 4 gameplay using both human players and automated races. Gamma-World \citep{manualdd563d0a7a59} and PAWA \citep{manual8684379f6590} also collect scripted multiplayer Minecraft gameplay, while TeamCraft \citep{manual6f2128dba343} provides planner-generated multi-agent demonstrations.

For human gameplay, MultiWorld (Wu et al., 2026) \citep{multiworld} records 500 hours of It Takes Two and retains 100 hours after filtering out cutscenes, idle periods and other unsuitable segments. Origin Lab \citep{manual-20} records approximately 16 hours with six to eight human players.

Hu et al.~(2026) \citep{mira} collect 12,454.5 synchronized hours of four-player Rocket League gameplay using bots, including 9,998.1 hours of unmodified bot gameplay used for training. While this approach is scalable, it does not capture human gameplay for modelling human populations in multi-agent imitation learning.

Our approach uses existing replay files from professional gameplay, allowing us to scale human data collection without recruiting players or recording new matches. To our knowledge, CounterStrike-25K is the largest publicly available synchronized multi-view dataset of human gameplay, providing \textasciitilde25,000 POV-hours, including \textasciitilde1,250 hours synchronized across all ten players and \textasciitilde3,250 hours synchronized with at least two players. This is over \textasciitilde10x larger than MultiWorld's retained synchronized duration, with five times as many player perspectives.

\begin{table}[htbp]\centering\small
\caption{Synchronized gameplay hours count shared timelines once. CounterStrike-25K: \textasciitilde3,250 hours with at least two POVs present (\textasciitilde3,300 round-hours), including \textasciitilde1,250 with all ten POVs present. Solaris: 6.32M frames/player at 20 FPS. *PAWA includes single-player episodes.}\label{tab:synchronized-gameplay-hours-count-shared-timelines-once-counterstrike-25k-3-250-hours-with-at-least-two-povs-present-3-300-round-hours-including-1-250-with-all-ten-povs-present-solaris-6-32m-frames-player-at-20-fps-pawa-includes-single-player-episodes}
\setlength{\tabcolsep}{3pt}\renewcommand{\arraystretch}{1.08}
\begin{tabular}{@{}>{\RaggedRight\arraybackslash}p{\dimexpr0.34000\linewidth-6.12000pt\relax}>{\RaggedRight\arraybackslash}p{\dimexpr0.23000\linewidth-4.14000pt\relax}>{\RaggedRight\arraybackslash}p{\dimexpr0.18000\linewidth-3.24000pt\relax}>{\RaggedRight\arraybackslash}p{\dimexpr0.25000\linewidth-4.50000pt\relax}@{}}
\toprule
Dataset & Players & POVs & Synchro\-nized hours \\
\midrule
MultiVerse & Humans + bots & 2 & \textgreater4 \\
Solaris & Bots & 2 & \textasciitilde87.8 \\
MultiWorld & Humans & 2 & 100 \\
Origin Lab & Humans & 6--8 & \textasciitilde16 \\
PAWA & Bots & 1, 2, 4, 8, 16 & 278.5* \\
Hu et al., 2026 & Bots & 4 & \textasciitilde1000 released \\
Counter\allowbreak{}Strike-25K & Humans & 10 & \textasciitilde1,250 \\
\bottomrule
\end{tabular}
\end{table}

\subsection{CounterStrike works}\label{sec:counterstrike-works}

Pearce \& Zhu (2022) \citep{pearce} established an early precedent for learning CounterStrike from pixels. They collected 95 hours of CS:GO deathmatch gameplay by spectating online players and inferred actions from game metadata using a rule-based inverse dynamics model. They additionally recorded approximately 4.6 hours of expert gameplay with directly logged actions. Their images are 280×150 pixels, limiting detail for distant players.

AMuCS \citep{manuala5e392d40d85} captures approximately 12 hours of synchronized, two- or four-player CS:GO team deathmatch, alongside eye gaze, facial features, physiological signals, keyboard/mouse inputs and game logs. ESTA \citep{esta} provides synchronized player trajectories and game events from 1,558 professional CS:GO demos, but does not include rendered gameplay video.

X-Ego-CS (Wang et al., 2025) \citep{xego} provides 124 player-view hours of synchronized CS2 gameplay from 45 matches on Mirage, alongside state-action trajectories and game events. Videos are recorded at 720p and 30 FPS, covering each player's alive period within a round.

There have also been model training works. Alonso et al.~(2024) \citep{diamond} train DIAMOND's CS:GO world model on 87 hours from Pearce \& Zhu's dataset. Durst et al.~(2024) \citep{manual-8} release CSKnow, comprising 123 hours of professional CS:GO gameplay traces sampled at 16 Hz, curated from 1,156 hours of Dust2 demos. They use this dataset to train MLMove's team movement model without visual inputs.

Following our initial public announcement of CounterStrike-1K (detailed in Appendix~\ref{sec:counterstrike-1k}), other CounterStrike datasets were announced or released, including EgoCS-400K \citep{egocs}, RekaCS2-10k \citep{manual-23} and OpenCS2 \citep{opencs2}. As of November 2026, EgoCS-400K remains unreleased despite its announcement in June 2026. RekaCS2-10k reported over 10,000 hours, but was subsequently removed following a takedown notice from Valve. Although its rendering code remains available, it does not provide the source demos or their download links, preventing researchers from reproducing the original dataset. OpenCS2 provides approximately 2,974 player-view hours. However, our QA identified victory screens and player disconnects affecting 37.33 hours when excluding affected rounds, approximately 1.26\% of the release (Appendix~\ref{sec:related-datasets}). Its generation and rendering pipeline is not public, limiting independent reproduction of its collection and filtering.

CounterStrike-25K provides \textasciitilde25,000 player-view hours, approximately 8.4x the size of OpenCS2 and over 200x the size of X-Ego-CS and Pearce \& Zhu's 95-hour gameplay dataset. We additionally provide player and weapon masks and camera parameters across the dataset, plus ground-truth depth and 3D poses for selected subsets, which would require complete re-rendering for OpenCS2. Our capture includes post-death animations and the playable period after a round is won, preserving strategic actions such as collecting dropped weapons. We use demos recorded after CS2's reload update, ensuring that reload animations reflect the current updated game behaviour.

\begin{table}[htbp]\centering\footnotesize
\caption{Counter-Strike datasets. Video hours sum POVs; synchronized hours count shared timelines once. Poses are 3D skeletons. ✓ available; ✗ absent; --- unreported/unverified. ¹ Depth and 3D poses are released for subsets.}\label{tab:counter-strike-datasets-video-hours-sum-povs-synchronized-hours-count-shared-timelines-once-poses-are-3d-skeletons-available-absent-unreported-unverified-depth-and-3d-poses-are-released-for-subsets}
\setlength{\tabcolsep}{3pt}\renewcommand{\arraystretch}{1.08}
\begin{tabular}{@{}>{\RaggedRight\arraybackslash}p{\dimexpr0.12749\linewidth-7.64940pt\relax}>{\RaggedRight\arraybackslash}p{\dimexpr0.12351\linewidth-7.41036pt\relax}>{\RaggedRight\arraybackslash}p{\dimexpr0.09562\linewidth-5.73705pt\relax}>{\RaggedRight\arraybackslash}p{\dimexpr0.10359\linewidth-6.21514pt\relax}>{\RaggedRight\arraybackslash}p{\dimexpr0.11554\linewidth-6.93227pt\relax}>{\RaggedRight\arraybackslash}p{\dimexpr0.07570\linewidth-4.54183pt\relax}>{\RaggedRight\arraybackslash}p{\dimexpr0.08765\linewidth-5.25896pt\relax}>{\RaggedRight\arraybackslash}p{\dimexpr0.06375\linewidth-3.82470pt\relax}>{\RaggedRight\arraybackslash}p{\dimexpr0.06375\linewidth-3.82470pt\relax}>{\RaggedRight\arraybackslash}p{\dimexpr0.07968\linewidth-4.78088pt\relax}>{\RaggedRight\arraybackslash}p{\dimexpr0.06375\linewidth-3.82470pt\relax}@{}}
\toprule
Dataset & Announced & Video hours ↑ & Synchro\-nized hours ↑ & Single-map video hours ↑ & Avail\-able & Code released & Depth & Masks & Camera params & Poses \\
\midrule
Pearce \& Zhu & 2021 & ≈99.6 & --- & ≈98.3 (Dust2) & ✓ & ✓ & ✗ & ✗ & ✗ & ✗ \\
ESTA & Sep 2022 & --- & --- & --- & ✓ & ✓ & ✗ & ✗ & ✗ & ✗ \\
CSKnow / MLMove & Aug 2024 & --- & 123 & --- & ✓ & ✓ & ✗ & ✗ & ✗ & ✗ \\
AMuCS & 2024 & ≈37.8 & ≈11.8 & --- & ✓ & ✓ & ✗ & ✗ & ✗ & ✗ \\
X-Ego-CS & Oct 2025 & ≈124 & --- & ≈124 (Mirage) & ✓ & ✓ & ✗ & ✗ & ✗ & ✗ \\
OpenCS2 & May 2026 & 2,974.2 & 528 & 611.66 (Dust2) & ✓ & ✗ & ✗ & ✗ & ✗ & ✗ \\
EgoCS-400K & Jun 2026 & \textasciitilde10,000 unreleased & --- & --- & ✗ & ✗ (incomplete) & ✗ & ✗ & ✗ & ✗ \\
RekaCS2-10k & Jun 2026 & \textasciitilde10,000 withdrawn & --- & --- & ✗ & ✓ & ✗ & ✗ & ✗ & ✗ \\
Counter\allowbreak{}Strike-25K & May 2026, extended Nov 2026 & \textasciitilde25,000 & \textasciitilde1,250 & \textasciitilde10,000 (Dust2) & ✓ & ✓ & ✓¹ & ✓ & ✓ & ✓¹ \\
\bottomrule
\end{tabular}
\end{table}

\section{CounterStrike-25K}\label{sec:counterstrike-25k}

\subsection{Background}\label{sec:background}

\subsubsection{CounterStrike-2}\label{sec:counterstrike-2}

Counter-Strike is a tactical first-person shooter series from Valve that began in 1999. Since then, there have been several releases, most recently Counter-Strike: Global Offensive (CS:GO) and Counter-Strike 2 (CS2, built on Valve's Source 2 engine).

CS2 is Valve's most active game, with over one million concurrent players recorded on Steam as of November 2026. It has a significant developer community, with great libraries (which we benefit from) and regular tournaments with professional players.

\subsubsection{Competitive}\label{sec:competitive}

The CounterStrike-2 `competitive' game mode is a 5v5 match between `Terrorists' (T) and `Counter-Terrorists' (CT). CT must defend bomb sites on a map whereas T try to plant and detonate a bomb. The match typically is 30-60 minutes and is split into rounds lasting at most 3 minutes each. The first team to win 13 rounds wins. The teams are assigned at the beginning of the match; after 12 rounds are played, the teams switch side (i.e.~CT team becomes T and T team becomes CT).

The round itself is split into several phases: a 15 second `freeze' phase where teams cannot move but can buy weapons, utility, armor from the shop (there is an additional 5 seconds of buy time after the freeze phase ends). After the freeze phase, the `live' phase begins where the round begins and players can move around.

A round is won by CT if they a) eliminate all T players, b) do not let them to plant the bomb within the 2-min time limit or c) defuse the planted bomb before it detonates.

A round is won by T if they a) eliminate all CT players or b) plant and detonate the bomb successfully.

Finally, when a team has won there is a \textasciitilde5-7 second `round\_end' phase, during which alive players typically collect better dropped weapons.

\subsubsection{Demo Replay Files}\label{sec:demo-replay-files}

A CounterStrike-2 `replay' file commonly called `demo' (and uses a \texttt{.dem} file format) is a tick-based server recording (typically 64 ticks per second) of all player actions, states and events in a CounterStrike match. This enables replay of an entire recorded match from all player perspectives through a CounterStrike client.

Due to CounterStrike's enormous and dedicated community, such demo files are abundant and uploaded to sites like HLTV and FACEIT.

We source our demos from HLTV, which hosts these demos publicly and consists of gameplay from professional tournaments (which we found to be higher quality than platforms like FACEIT, detailed in Appendix~\ref{sec:demo-source}).

\subsection{Dataset Overview}\label{sec:dataset-overview}

The dataset is available on \href{https://huggingface.co/datasets/ArnieRamesh/CounterStrike-Dataset}{Hugging Face}, with rendering, annotation and data-loading code on \href{https://github.com/AnirudhhRamesh/CounterStrike-Dataset}{GitHub} and visualizations on the \href{https://anirudhhramesh.github.io/counterstrike/}{project page}.

Each round contains synchronized recordings from all ten player perspectives, paired with audio and frame-aligned annotations.

\begin{figure}[htbp]\centering\includegraphics[width=\linewidth,height=.78\textheight,keepaspectratio]{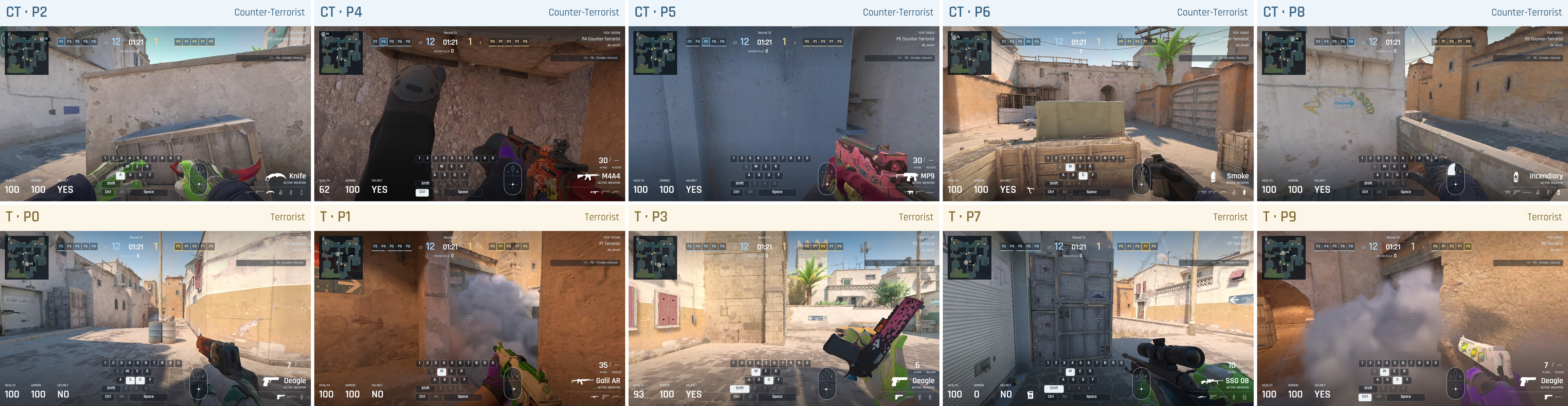}
\caption{Synchronized gameplay from all ten player perspectives in a single round.}\label{fig:synchronized-gameplay-from-all-ten-player-perspectives-in-a-single-round}
\end{figure}

Each player-view clip includes the following data, with 3D poses provided in the smaller subsets:

\begin{itemize}
\tightlist
\item
  \textbf{Actions:} movement keys, mouse-angle changes, firing, reloading, weapon selection and other controls.
\item
  \textbf{States:} position, viewing direction, velocity, inventory, ammunition, health and armor.
\item
  \textbf{Events:} weapon firing, damage, kills, utility use, bomb plants and other game events.
\item
  \textbf{Cameras and poses:} camera position, orientation, field of view and animated model poses, which can be used to reconstruct player and weapon masks.
\end{itemize}

The appendix provides the file layout and complete schemas. Actions, states and events are also available as standalone Parquet tables, allowing researchers to select gameplay scenarios without downloading the videos.

We include cameras, bounding boxes, and player and weapon segmentation masks across all releases. CounterStrike-0.1K additionally includes ground-truth depth, and both CounterStrike-0.1K and CounterStrike-1K include 3D skeletal poses. We omit 3D poses from CounterStrike-10K and CounterStrike-25K due to storage constraints, though we can release them if there is significant community demand and additional Hugging Face storage support. Researchers can also extract depth and poses using our rendering code.

\begin{figure}[htbp]\centering\includegraphics[width=\linewidth,height=.78\textheight,keepaspectratio]{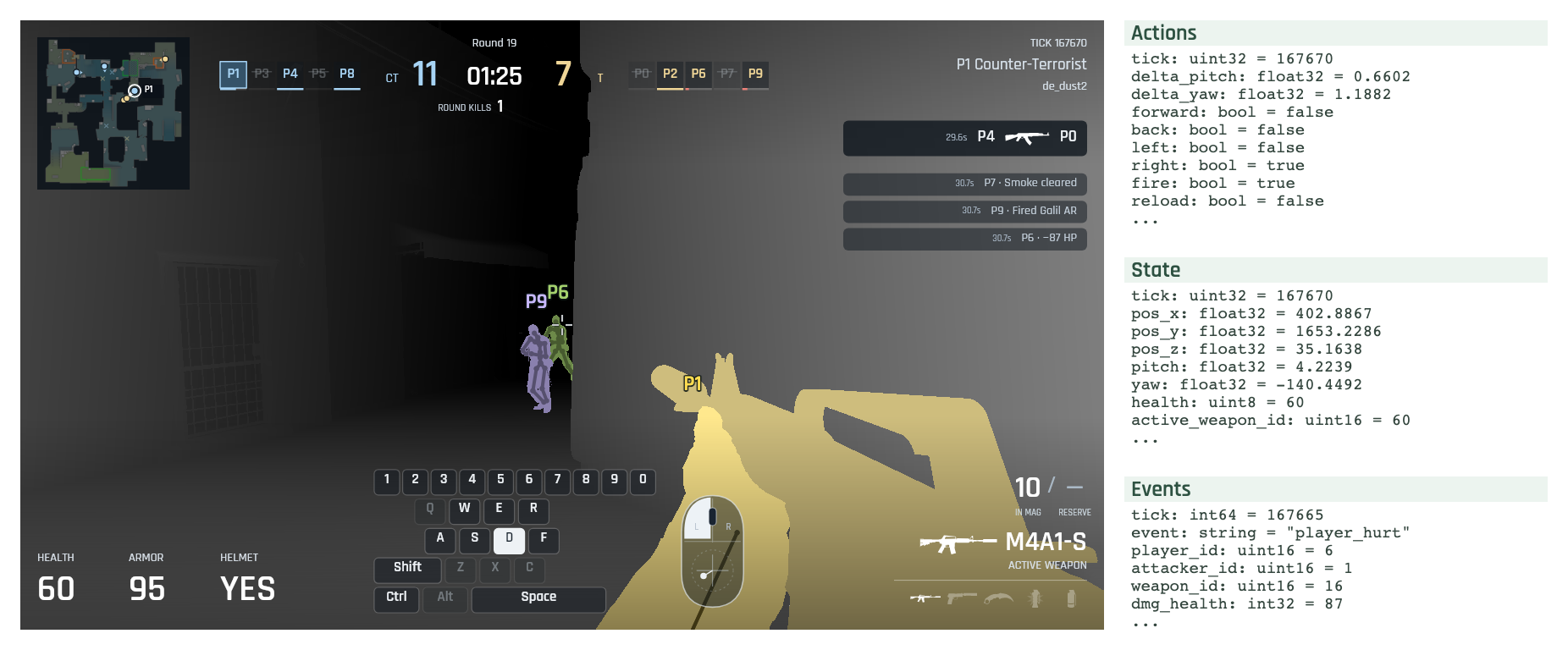}
\caption{Example RGB frame with depth, player and weapon masks, and recorded actions, states and events.}\label{fig:example-rgb-frame-with-depth-player-and-weapon-masks-and-recorded-actions-states-and-events}
\end{figure}

Dataset distributions across maps, team sides, equipped weapons and inactivity periods are shown in Appendix~\ref{sec:dataset-composition}.

\subsection{Dataset Construction}\label{sec:dataset-construction}

\subsubsection{Round construction}\label{sec:round-construction}

As detailed in Section~\ref{sec:competitive}, a match consists of several rounds. For each round, we extract a clip for every player, containing video, audio, actions, states and rendering metadata. Each clip covers the player's time alive during the round, with an additional 1.5 seconds of footage after death.

We construct these clips as follows:

\begin{enumerate}
\def\labelenumi{\arabic{enumi}.}
\tightlist
\item
  Identify each round's start and end ticks.
\item
  Identify each player's spawn and death ticks within the round. Players typically spawn at the start of the round.
\item
  Extract the corresponding actions, states and events, aligning the original 64 Hz demo data with the 32 FPS video timeline.
\end{enumerate}

This produces a list of clip sequences, such as {[}(pov\_0, spawn\_tick, death\_tick + 1.5 seconds), (pov\_1, \ldots){]}.

We pass these sequences to CS Demo Manager, a community-maintained tool that controls demo playback in the Counter-Strike client. The client replays the specified tick intervals, and we capture and encode the resulting video and audio.

We then verify alignment between the video frames and annotation tables, run our quality checks, package the clips into shards and upload them.

We describe capture optimizations and the collection of additional modalities in the Appendix~\ref{sec:rendering-set-up}

\subsubsection{Rendering pipeline}\label{sec:rendering-pipeline}

We render the dataset using a fleet of AWS GPU instances. The pipeline parses and filters demos, captures gameplay, verifies recordings and packages accepted clips into WebDataset \citep{manual-1} shards. These stages run concurrently across different demos, allowing completed shards to be uploaded while other matches are still rendering.

We improve throughput by running five CS2 containers per G6.4xlarge instance, recording clips sequentially without restarting the game between ordinary clips, and passing rendered frames directly to the GPU's NVENC encoder. On our three-demo benchmark, these changes increase end-to-end throughput from 32.7 to 178.2 FPS, a 5.46× improvement. At the measured throughput, rendering 25,000 POV-hours would cost approximately \$6,000 in compute, excluding storage, data transfer, failed jobs and repeated renders.

\begin{figure}[htbp]\centering\includegraphics[width=\linewidth,height=.78\textheight,keepaspectratio]{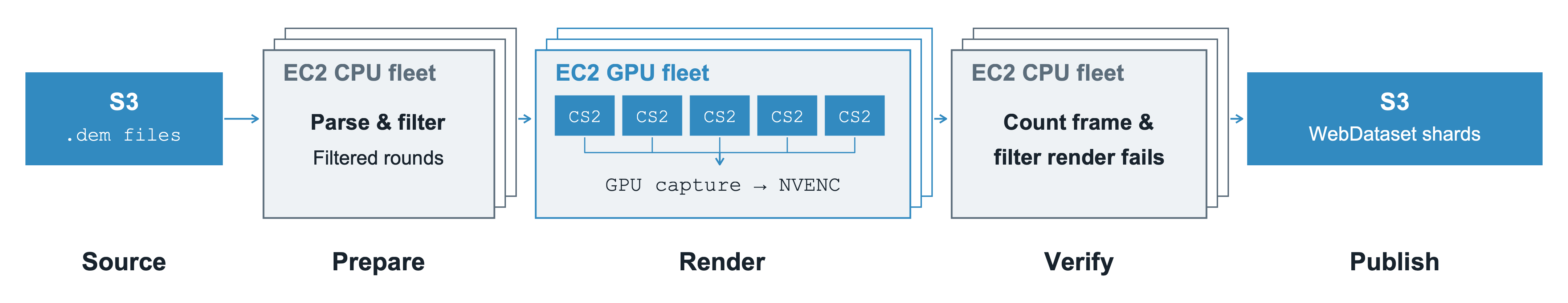}
\caption{Demos are parsed and filtered, rendered by the GPU fleet, checked for rendering failures and packaged into WebDataset shards for upload to S3.}\label{fig:demos-are-parsed-and-filtered-rendered-by-the-gpu-fleet-checked-for-rendering-failures-and-packaged-into-webdataset-shards-for-upload-to-s3}
\end{figure}

Appendix~\ref{sec:rendering-set-up} describes clip construction and capture, while Appendix~\ref{sec:cloud-infrastructure-cost-optimizations} details the infrastructure, throughput measurements and cost optimizations.

\subsubsection{QA}\label{sec:qa}

Given the scale of the dataset, we apply automated checks before and after rendering, followed by human review. We iteratively identify rendering failures, correct their causes and re-render affected clips.

\textbf{Pre-filtering.} We parse demos before rendering and exclude rounds that fail the following checks:

\begin{itemize}
\tightlist
\item
  Player count: Demos must contain exactly ten players, and all ten must be present at the start of each round. This also excludes demos containing additional spectators, such as coaches.
\item
  Round winner: Rounds must have a recorded winner, excluding many warm-up and interrupted rounds.
\item
  Disconnects: No player may disconnect while alive.
\item
  Duration: Rounds must last between 10 and 180 seconds.
\item
  Position changes: We reject rounds containing implausible player movement exceeding 4,000 game units per second.
\item
  Unusual inactivity: We reject rounds with unusually little movement or players remaining near their spawn positions.
\end{itemize}

If a clip fails these checks, we exclude the entire round.

\textbf{Post-filtering.} After rendering, we check for:

\begin{itemize}
\tightlist
\item
  Missing files: Video and audio must be present for every clip.
\item
  Decoding failures: We fully decode each video to detect corruption and count its frames, since container frame-count metadata can be inaccurate.
\item
  Frozen gameplay: We flag clips where recorded movement inputs are not accompanied by corresponding changes in the video.
\item
  Black frames: We sample frames throughout each clip to detect black recordings.
\item
  Duplicate viewpoints: We check for repeated player views caused by failed spectator-selection commands.
\end{itemize}

\begin{figure}[htbp]\centering\includegraphics[width=\linewidth,height=.78\textheight,keepaspectratio]{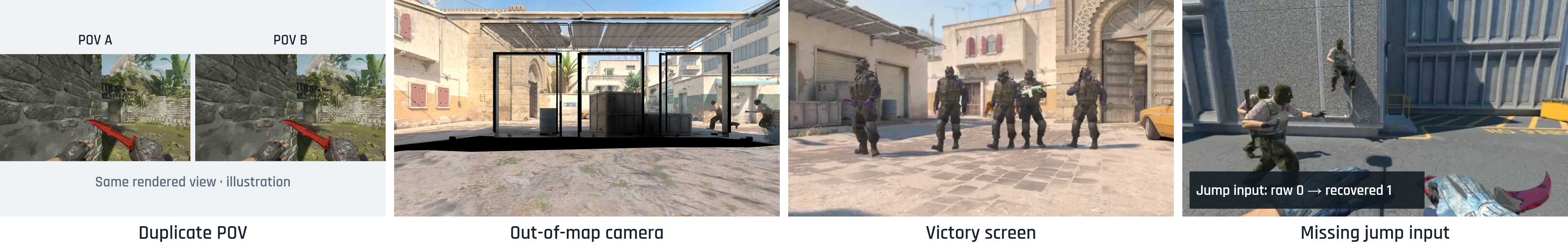}
\caption{Examples of rendering failures identified during quality assurance.}\label{fig:examples-of-rendering-failures-identified-during-quality-assurance}
\end{figure}

\textbf{Human audits}

We first review clips flagged by automated checks. When we identify a systematic failure, we correct the preprocessing or rendering pipeline and re-render affected clips. This process helped identify the victory-screen and half-time pause issues described in Appendix~\ref{sec:clip-construction}. We also examine false positives and adjust the checks accordingly. For example, scoped views and dark scenes can trigger black-frame detection despite containing valid gameplay.

We then review randomly sampled rounds at two levels:

\begin{itemize}
\tightlist
\item
  Fine-grained review: We watch all player perspectives from start to finish, checking video and audio quality and their alignment with recorded actions, states and events. This helps identify systematic errors, such as missing jump inputs.
\item
  Coarse-grained review: We inspect randomly selected ten-second windows across player perspectives to check for rendering failures that passed automated filtering.
\end{itemize}

\textbf{Coverage}

The table below summarizes filtering and selection for CounterStrike-25K. Hours are summed across player perspectives.

\begin{table}[htbp]\centering\small
\caption{Filtering and selection of the CounterStrike-25K subset.}\label{tab:filtering-and-selection-of-the-counterstrike-25k-subset}
\setlength{\tabcolsep}{3pt}\renewcommand{\arraystretch}{1.08}
\begin{tabular}{@{}>{\RaggedRight\arraybackslash}p{\dimexpr0.48000\linewidth-5.76000pt\relax}>{\RaggedRight\arraybackslash}p{\dimexpr0.24000\linewidth-2.88000pt\relax}>{\RaggedRight\arraybackslash}p{\dimexpr0.28000\linewidth-3.36000pt\relax}@{}}
\toprule
Pipeline stage & POV-hours & Details \\
\midrule
Original raw demos & \textasciitilde43,800 & 11,470 raw demo inputs (9,382 unique demos / 38,191.24 unfiltered POV-hours passed preprocessing; 1,476 excluded, 497 failed). \\
Avail\-able after filtering & 32,560.70 & 8,667 eligible post-reload-patch demos after removing split-map and Workshop demos. \\
Selected match pool & 27,285.52 & 7,144 matches, 141,043 rounds and 1,410,430 player-view clips. \\
Verified release & \textasciitilde25,000 & \textasciitilde9,824 verified Dust2 hours plus \textasciitilde2,143 hours per remaining map (\textasciitilde24,824 total). \\
\bottomrule
\end{tabular}
\end{table}

\section{Experiments}\label{sec:experiments}

We provide data loaders for training action and world models. We demonstrate their use by training MIRA \citep{mira} for world modeling and fine-tuning OpenP2P for action prediction on our dataset.

\subsection{MIRA: Shared world model}\label{sec:mira-shared-world-model}

We adapt MIRA to CounterStrike gameplay. For the single-view experiment, we train a 44.83M-parameter model on CounterStrike-1K (see Appendix~\ref{sec:counterstrike-1k}), using 168 × 308 images at 8 Hz. We combine button presses and sum mouse-angle changes over four-frame intervals to align the original 32 Hz controls with the model's frame rate.

We test whether the model responds to recorded actions by comparing them with actions from the same player slot in another round. Both predictions use the same starting frames, checkpoint and sampling noise. Across 69 held-out rounds containing 690 player views, recorded actions reduce motion prediction error by 14.2\%.

\begin{table}[htbp]\centering\small
\caption{Motion prediction error measured using optical-flow endpoint error. The percentage reduction is calculated from unrounded values.}\label{tab:motion-prediction-error-measured-using-optical-flow-endpoint-error-the-percentage-reduction-is-calculated-from-unrounded-values}
\setlength{\tabcolsep}{3pt}\renewcommand{\arraystretch}{1.08}
\begin{tabular}{@{}>{\RaggedRight\arraybackslash}p{\dimexpr0.57292\linewidth-3.43754pt\relax}>{\RaggedRight\arraybackslash}p{\dimexpr0.42708\linewidth-2.56246pt\relax}@{}}
\toprule
Actions & Motion error ↓ \\
\midrule
Recorded & \textbf{0.0352} \\
Shuffled across rounds & 0.0411 \\
\bottomrule
\end{tabular}
\end{table}

\begin{figure}[htbp]\centering\includegraphics[width=\linewidth,height=.78\textheight,keepaspectratio]{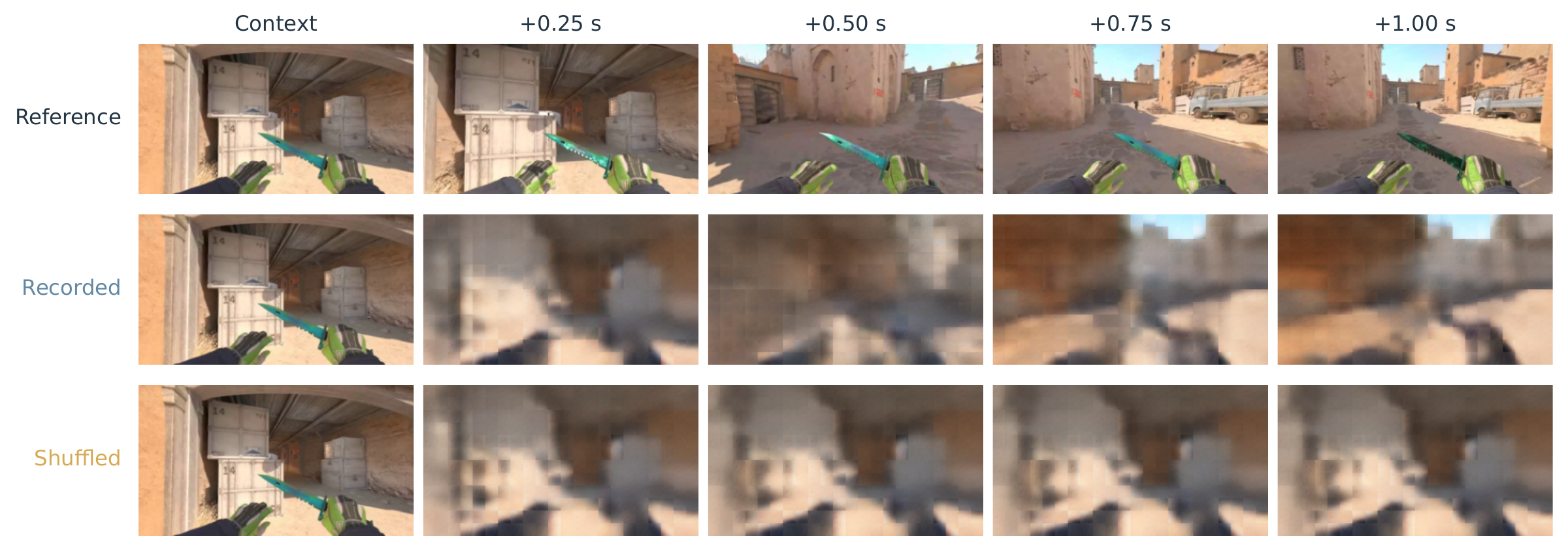}
\caption{MIRA rollouts with recorded and shuffled actions. Recorded actions turn the view towards the open area, while shuffled actions keep it near the starting view.}\label{fig:mira-rollouts-with-recorded-and-shuffled-actions-recorded-actions-turn-the-view-towards-the-open-area-while-shuffled-actions-keep-it-near-the-starting-view}
\end{figure}

We separately test whether synchronized views improve training. We train three pairs of ten-player models with matched initialization, model size, training budget and amount of data. One model receives ten views from the same round; the other receives video--action pairs from different rounds, preserving the correct actions for each view.

Synchronized training produces a lower loss in all three pairs, with an average reduction of 0.482\%. However, the confidence interval across the three seeds includes zero, so this experiment does not establish a reliable benefit from synchronization.

A ten-player MIRA rollout is shown in Appendix~\ref{sec:multi-view-mira-rollout}.

\subsection{OpenP2P: Action model}\label{sec:openp2p-action-model}

We fine-tune the released Open Pixel2Play 600M model to predict keyboard and mouse actions from CounterStrike gameplay. We use 201,762 T-side training clips from CounterStrike-10K, totaling 4,017.34 POV-hours, and 25,698 validation clips totaling 510.42 POV-hours. Training and validation use separate matches.

The model receives 640 × 360 images and predicts actions at 16 Hz. Our controller applies these actions in CS2 at 32 Hz. We train for 24 hours on 32 GH200 GPUs.

We evaluate the final checkpoint in fifteen 60-second trials: five fixed seeds, each tested with a knife, AK-47 or Glock as the starting weapon. Opponents remain passive, and the player carries a bomb. The policy moves and fires but records no damage, kills or bomb plants. Earlier checkpoints occasionally deal damage, but the results do not show consistent improvement with training.

These experiments demonstrate training and evaluation using the released data, while highlighting the remaining difficulty of learning purposeful gameplay through imitation.

\begin{figure}[htbp]\centering\includegraphics[width=\linewidth,height=.78\textheight,keepaspectratio]{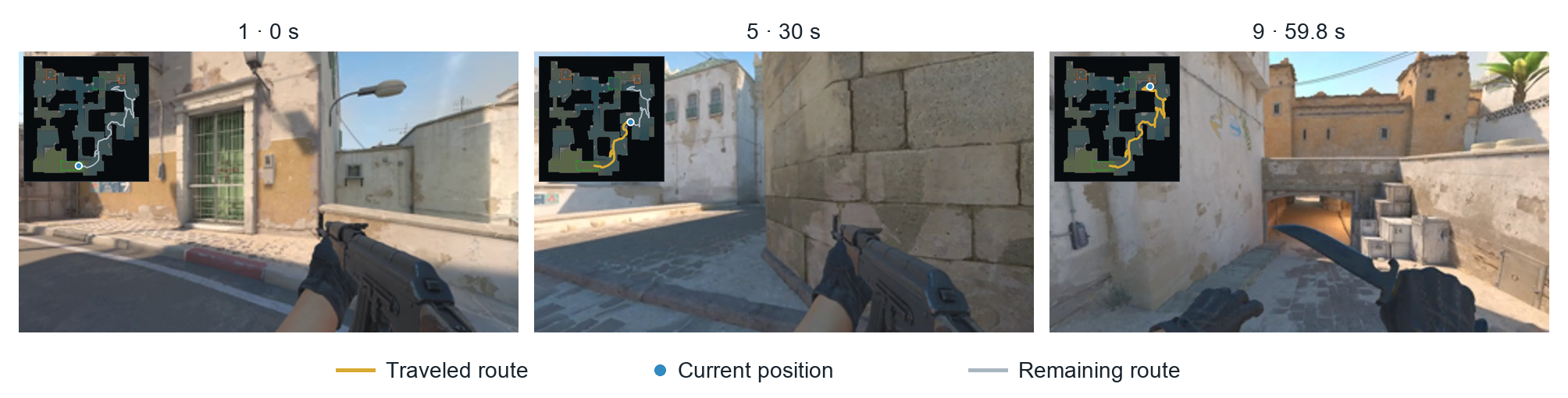}
\caption{Three frames at 0, 30 and 59.8 seconds from an OpenP2P rollout on Dust2. Each minimap shows the traveled route in gold, the current position in blue and the remaining route in grey. The minimap is included for inspection and is not provided to the policy.}\label{fig:three-frames-at-0-30-and-59-8-seconds-from-an-openp2p-rollout-on-dust2-each-minimap-shows-the-traveled-route-in-gold-the-current-position-in-blue-and-the-remaining-route-in-grey-the-minimap-is-included-for-inspection-and-is-not-provided-to-the-policy}
\end{figure}

The full nine-frame rollout is shown in Appendix~\ref{sec:full-openp2p-rollout}.

\section{Licensing}\label{sec:licensing}

We construct the dataset from publicly available professional match demos hosted by HLTV. Released dataset artifacts are distributed under CC BY-NC 4.0, to the extent of our rights. Counter-Strike 2 and its underlying game assets remain the property of Valve Corporation. We provide source-demo links rather than redistributing the demos, and credit HLTV and tournament sources. We honor rights-holder and takedown requests, updating the release accordingly.

\section{Conclusion}\label{sec:conclusion}

We introduce CounterStrike-25K, to the best of our knowledge the largest publicly available synchronized multi-view dataset of human gameplay, and one of the largest gameplay datasets by total player-view hours. It provides over 25,000 hours of professional Counter-Strike 2 gameplay across eight maps, with synchronized player perspectives paired with audio, replay-derived controls, game states and events, and player and weapon segmentation masks, cameras and bounding boxes, plus ground-truth depth and 3D poses for selected subsets. We release our dataset alongside the rendering \& QA code, enabling researchers to reproduce, extend and adapt the dataset. We hope CounterStrike-25K provides a foundation for learning skilled multi-agent human behavior and studying how multiple agents' actions shape a shared world.

\section*{Acknowledgements}

We thank \href{https://x.com/olivercameron}{Oliver Cameron} at \href{https://odyssey.systems}{Odyssey} for a compute grant; \href{https://arthurgervais.com}{Professor Arthur Gervais} for academic support during this work; \href{https://wendlerc.github.io/}{Chris Wendler} for his support; Tim Pearce for answering our questions about his dataset release; Daniel van Strien for his support with dataset hosting and storage grants; and the maintainers and contributors of CS Demo Manager, demoparser2, Source 2 Viewer, AWPy, and the broader Counter-Strike open-source community for the tools that enabled this research.

{\sloppy

}

\clearpage\appendix

\section{Demos}\label{sec:demos}

\subsection{Demo source}\label{sec:demo-source}

We use publicly hosted professional match demos from HLTV and include their original download links. We prefer professional matches because they provide longer, more continuous gameplay with fewer player disconnects. We compare 299 professional demos with 462 ranked FACEIT demos across six shared maps, covering approximately 130 match-hours from each source, with per-map exposure matched within 1.4\%.

\begin{table}[htbp]\centering\small
\caption{Comparison of professional and ranked FACEIT gameplay across six shared maps.}\label{tab:comparison-of-professional-and-ranked-faceit-gameplay-across-six-shared-maps}
\setlength{\tabcolsep}{3pt}\renewcommand{\arraystretch}{1.08}
\begin{tabular}{@{}>{\RaggedRight\arraybackslash}p{\dimexpr0.48000\linewidth-5.76000pt\relax}>{\RaggedRight\arraybackslash}p{\dimexpr0.24000\linewidth-2.88000pt\relax}>{\RaggedRight\arraybackslash}p{\dimexpr0.28000\linewidth-3.36000pt\relax}@{}}
\toprule
Measure & FACEIT & Professional \\
\midrule
Mean player trajectory & 49.73 s & 72.38 s \\
Mean time with all ten players alive & 18.48 s & 36.27 s \\
Disconnects while alive per 1,000 player-rounds & 1.644 & 0.046 \\
\bottomrule
\end{tabular}
\end{table}

On 18 March 2026, Valve changed reloading so that ammunition remaining in a discarded magazine is lost rather than returned to the reserve. We therefore filter for demos recorded after this update so that the dataset follows the same reload rules as our evaluation environment.

We replay CounterStrike-25K using two compatible client builds:

\begin{table}[htbp]\centering\small
\caption{Playback clients for the CounterStrike-25K selection (7,144 demos). CounterStrike-0.1K and CounterStrike-1K use CS2 1.41.9.0 exclusively.}\label{tab:playback-clients-for-the-counterstrike-25k-selection-7-144-demos-counterstrike-0-1k-and-counterstrike-1k-use-cs2-1-41-9-0-exclusively}
\setlength{\tabcolsep}{3pt}\renewcommand{\arraystretch}{1.08}
\begin{tabular}{@{}>{\RaggedRight\arraybackslash}p{\dimexpr0.30000\linewidth-7.20000pt\relax}>{\RaggedRight\arraybackslash}p{\dimexpr0.20000\linewidth-4.80000pt\relax}>{\RaggedRight\arraybackslash}p{\dimexpr0.18000\linewidth-4.32000pt\relax}>{\RaggedRight\arraybackslash}p{\dimexpr0.16000\linewidth-3.84000pt\relax}>{\RaggedRight\arraybackslash}p{\dimexpr0.16000\linewidth-3.84000pt\relax}@{}}
\toprule
Playback client & Steam build & Demos & POV-hours & Share \\
\midrule
CS2 1.41.4.1 & 22627914 & 688 & 2,515.00 & 9.22\% \\
CS2 1.41.9.0 & 25815307 & 6,456 & 24,770.52 & 90.78\% \\
Total & --- & 7,144 & 27,285.52 & 100\% \\
\bottomrule
\end{tabular}
\end{table}

In our tested workloads, the older client required more GPU memory, limiting us to four concurrent containers rather than five on a G6.4xlarge. We account for this when scheduling rendering jobs, as described in Appendix~\ref{sec:optimizations}.

\section{Rendering Set-up}\label{sec:rendering-set-up}

\subsection{Clip construction}\label{sec:clip-construction}

We handle three edge cases when determining clip boundaries:

\begin{enumerate}
\def\labelenumi{\arabic{enumi}.}
\item
  Reset rounds. Tournament demos can contain warm-up or restarted rounds without a recorded winner, or repeated round IDs. We exclude rounds without a winner and retain only the final occurrence of each round ID.
\item
  Half-time pauses. After the twelfth round, the final round-end marker can include a 20--30-second pause during which players cannot move. We end the clips before this pause while retaining the playable period after the round is won.
\item
  Victory screens. On the final round, the final round-end marker may be missing. We fall back to the earlier round-end event to avoid recording the victory-screen animation.
\end{enumerate}

\subsection{Clip sub-sampling}\label{sec:clip-sub-sampling}

CS2 demo files are recorded at 64 ticks per second. We render at 32 FPS, so each video frame covers two demo ticks.

For actions, we combine the two ticks following the frame: a button is pressed if either tick records it, and mouse movements are summed. This preserves short inputs, such as a jump, which could be missed by simply taking every second tick. Weapon switches are recorded when the equipped weapon changes between frames. Any inputs after death are set to zero.

For states, we take the player state at the frame's tick, without interpolation.

We use the actual first captured tick and fully decoded video frame count, ensuring each frame has one matching action and state row.

\subsection{Gameplay capture}\label{sec:gameplay-capture}

We run Steam in offline mode and load a compatible CS2 client for each demo. We use CS Demo Manager (CSDM) to control playback and capture the selected player views. During development, we identified two issues that required additional handling.

Incorrect player selection. CSDM's command-line interface could occasionally record the default spectator view instead of the requested player. We traced this to an incorrectly initialized demo tick rate, which shortened the delay between seeking and selecting the player to a single tick. CS2 could then ignore the player-selection command. We corrected the tick rate, restoring the intended delay, and contributed the fix in pull request \#1389, which was merged upstream. We thank AkiVer for reviewing and merging the fix.

Victory-screen playback. During the final round, CS2 can enter the victory-screen state and retain it across a subsequent backward seek within the same process, causing later POVs of that round to record the victory screen instead of gameplay. We therefore run each POV of the final round in a fresh CS2 process while keeping Steam and the container open until the demo finishes (and reset containers after each demo).

Recording alignment. Capture does not always begin at the exact requested tick. We therefore record the actual first captured tick, frame0\_tick, in each clip's metadata and use it to align the video with its action and state annotations.

\subsection{Additional modalities capture}\label{sec:additional-modalities-capture}

CS2 uses the Source 2 engine and supports rendering through the Vulkan graphics API. Our custom Vulkan layer intercepts rendering operations to capture additional annotations.

\textbf{Depth}: We capture CS2's native 24-bit depth buffer alongside each RGB frame through our Vulkan capture layer. We quantize these values to 16 bits and store them using lossless FFV1 compression, providing frame-aligned, renderer-derived depth annotations. Due to the large storage requirements for depth, we only render and store it for CounterStrike-0.1K.

\begin{figure}[htbp]\centering\includegraphics[width=\linewidth,height=.78\textheight,keepaspectratio]{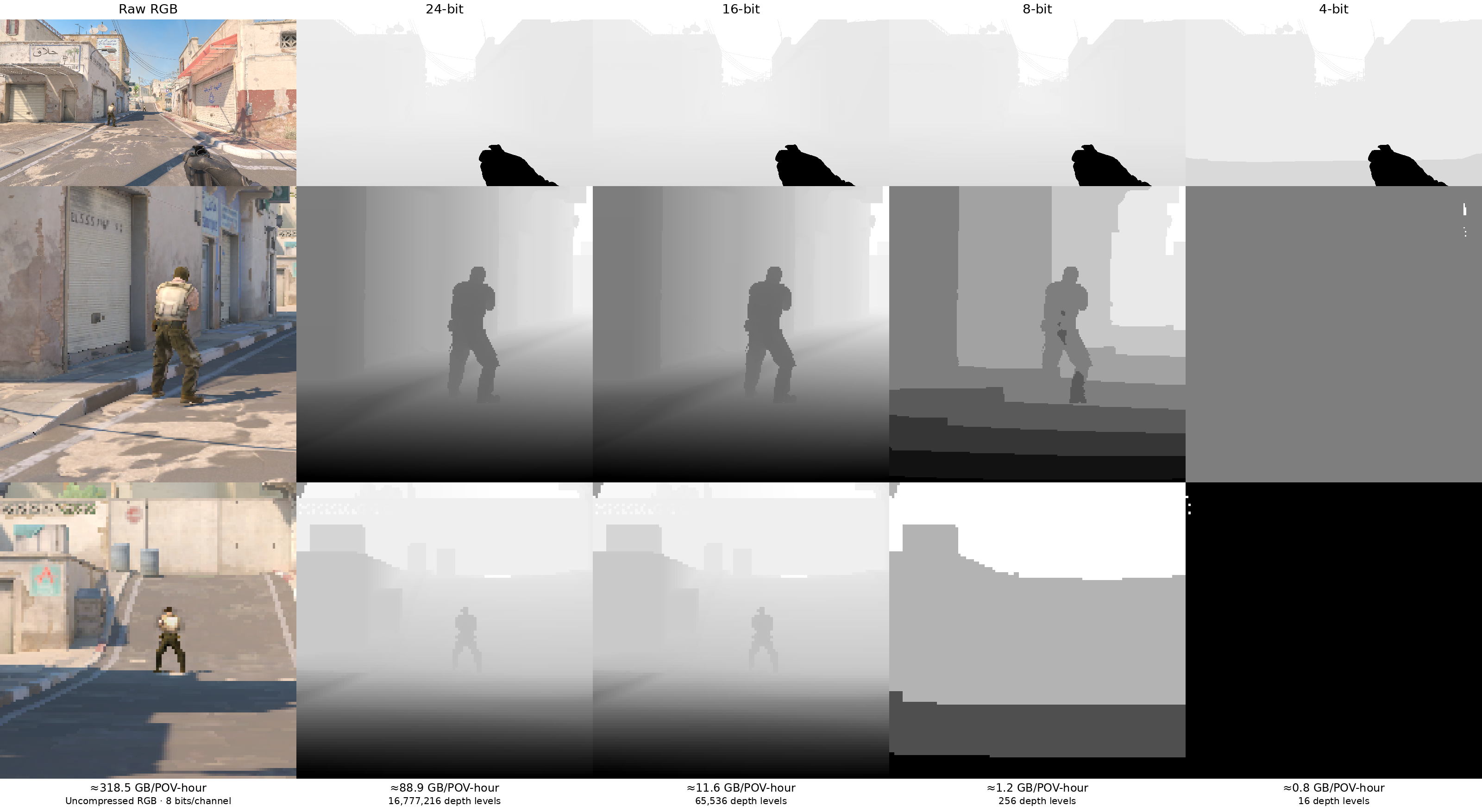}
\caption{16-bit quantization reduces storage by approximately 7.5× in the sampled scene while preserving image resolution. Lower precision loses depth detail, particularly for distant objects.}\label{fig:16-bit-quantization-reduces-storage-by-approximately-7-5-in-the-sampled-scene-while-preserving-image-resolution-lower-precision-loses-depth-detail-particularly-for-distant-objects}
\end{figure}

\textbf{Player and weapon masks}: We capture animated model poses and camera matrices alongside each RGB frame. Using game assets exported through Source 2 Viewer, we reconstruct player and weapon meshes and render their segmentation masks from the recorded camera view. We use map collision geometry and depth testing to account for occlusion by walls and other models.

Due to the large storage requirements of 3D skeletal poses, we only release them for CounterStrike-0.1K and CounterStrike-1K, while including camera parameters, bounding boxes, and player and weapon masks across all releases.

\section{Cloud Infrastructure \& Cost Optimizations}\label{sec:cloud-infrastructure-cost-optimizations}

\subsection{Cloud, OS \& Instances}\label{sec:cloud-os-instances}

We use Amazon Web Services (AWS) cloud over other providers, as they provided free credits and sufficient service quotas for our rendering workloads.

Table~\ref{tab:rendering-capable-gpu-instances-offered-on-aws-us-east-1-16-vcpus-4xlarge-hourly-prices-november-2026-spot-prices-are-medians-across-availability-zones} shows the GPU-based compute instances offered by AWS.

We use Ubuntu 24.04, which has lower On-Demand pricing than Windows across the instance types considered.

We restrict our benchmarks to NVIDIA GPUs to use a common NVENC encoding pipeline across GPU tiers. Supporting AMD would require a separate encoding backend, increasing implementation and benchmarking complexity.

\begin{table}[htbp]\centering\footnotesize
\caption{Rendering-capable GPU instances offered on AWS (us-east-1, 16 vCPUs, 4xlarge). Hourly prices, November 2026; Spot prices are medians across availability zones.}\label{tab:rendering-capable-gpu-instances-offered-on-aws-us-east-1-16-vcpus-4xlarge-hourly-prices-november-2026-spot-prices-are-medians-across-availability-zones}
\setlength{\tabcolsep}{3pt}\renewcommand{\arraystretch}{1.08}
\begin{tabular}{@{}>{\RaggedRight\arraybackslash}p{\dimexpr0.08664\linewidth-3.11891pt\relax}>{\RaggedRight\arraybackslash}p{\dimexpr0.15201\linewidth-5.47248pt\relax}>{\RaggedRight\arraybackslash}p{\dimexpr0.09353\linewidth-3.36707pt\relax}>{\RaggedRight\arraybackslash}p{\dimexpr0.18170\linewidth-6.54117pt\relax}>{\RaggedRight\arraybackslash}p{\dimexpr0.15717\linewidth-5.65801pt\relax}>{\RaggedRight\arraybackslash}p{\dimexpr0.17694\linewidth-6.36988pt\relax}>{\RaggedRight\arraybackslash}p{\dimexpr0.15201\linewidth-5.47248pt\relax}@{}}
\toprule
Instance & GPU & VRAM (GB) & Windows, on-demand (\$/hr) & Windows, Spot (\$/hr) & Ubuntu, on-demand (\$/hr) & Ubuntu, Spot (\$/hr) \\
\midrule
g4ad & AMD Pro V520 & 8 & 1.60 & 0.94 & 0.87 & 0.42 \\
g4dn & NVIDIA T4 & 16 & 1.94 & 0.86 & 1.20 & 0.46 \\
g6 & NVIDIA L4 & 24 & 2.06 & 0.90 & 1.32 & 1.07 \\
g6e & NVIDIA L40S & 48 & 3.74 & 1.31 & 3.00 & 1.67 \\
g7e & NVIDIA RTX PRO 6000 & 96 & 4.73 & 1.14 & 4.00 & 1.25 \\
\bottomrule
\end{tabular}
\end{table}

\subsection{Throughput optimizations}\label{sec:throughput-optimizations}

Our objective is to minimize AWS compute cost per rendered POV-hour. We examine CPU usage, frame capture and clip scheduling, then combine these improvements with concurrent rendering.

On the full three-demo workload, E2E throughput increases from 32.7 to 178.2 FPS on a G6.4xlarge, a 5.46× improvement. At a fixed instance price of USD 1.3232 per hour, this reduces the projected compute cost of rendering 25,000 POV-hours from approximately USD 32,400 to USD 5,940, an 81.7\% reduction. This projection assumes the measured throughput carries over to the full dataset and excludes storage, data transfer, failed jobs and repeated renders.

\subsubsection{Benchmarking workload}\label{sec:benchmarking-workload}

We use a fixed workload of three Dust2 demos sampled from CounterStrike-10K, covering 54 rounds, 540 player-view clips and approximately 8.75 player-view hours.

\begin{table}[htbp]\centering\small
\caption{Fixed three-demo workload for renderer benchmarking. Hours are calculated from 1,008,218 frames at 32 FPS.}\label{tab:fixed-three-demo-workload-for-renderer-benchmarking-hours-are-calculated-from-1-008-218-frames-at-32-fps}
\setlength{\tabcolsep}{3pt}\renewcommand{\arraystretch}{1.08}
\begin{tabular}{@{}>{\RaggedRight\arraybackslash}p{\dimexpr0.34000\linewidth-6.12000pt\relax}>{\RaggedRight\arraybackslash}p{\dimexpr0.23000\linewidth-4.14000pt\relax}>{\RaggedRight\arraybackslash}p{\dimexpr0.18000\linewidth-3.24000pt\relax}>{\RaggedRight\arraybackslash}p{\dimexpr0.25000\linewidth-4.50000pt\relax}@{}}
\toprule
Demo & CS2 version & Included rounds & Player-view hours \\
\midrule
f1298992a9 & 1.41.9.0 & 20 & 2.95 \\
2ab27aa9d3 & 1.41.9.0 & 23 & 4.08 \\
0a966e5335 & 1.41.4.1 & 11 & 1.72 \\
Total & Two client builds & 54 & 8.75 \\
\bottomrule
\end{tabular}
\end{table}

Before each measured run, we render a full round to warm up caches. The comparisons use 720p video at 32 FPS with the baseline rendering settings. NVENC uses CQ20, while the CPU-encoding baseline uses libx264 at CRF19.25. We later adjust the rendering and compression settings for the released dataset, as described in the storage appendix.

We report active FPS and end-to-end (E2E) FPS. Active FPS divides the total output frames by the wall-clock time during which at least one worker is capturing. E2E FPS includes downloading the demos, preparing the game, rendering, encoding and uploading the outputs. CPU-transfer runs encode after capture, whereas direct NVENC encodes during capture. We therefore use E2E FPS for the main comparison.

Most configurations have one measured run. The workload also covers only Dust2 and two client builds. These measurements guide our rendering setup, but do not establish performance across every map, demo or machine.

\subsubsection{Baseline analysis}\label{sec:baseline-analysis}

CPU usage. Increasing the CPU allowance from two to four vCPUs raises active throughput from 33.8 to 66.0 FPS. Increasing it further to eight vCPUs provides little additional improvement, reaching 67.3 FPS. This indicates limited CPU parallelism within one game instance, rather than establishing that the entire workload is single-core bound. GPU utilization is also low with one instance, suggesting that running multiple instances could improve aggregate throughput.

\begin{figure}[htbp]\centering\includegraphics[width=\linewidth,height=.78\textheight,keepaspectratio]{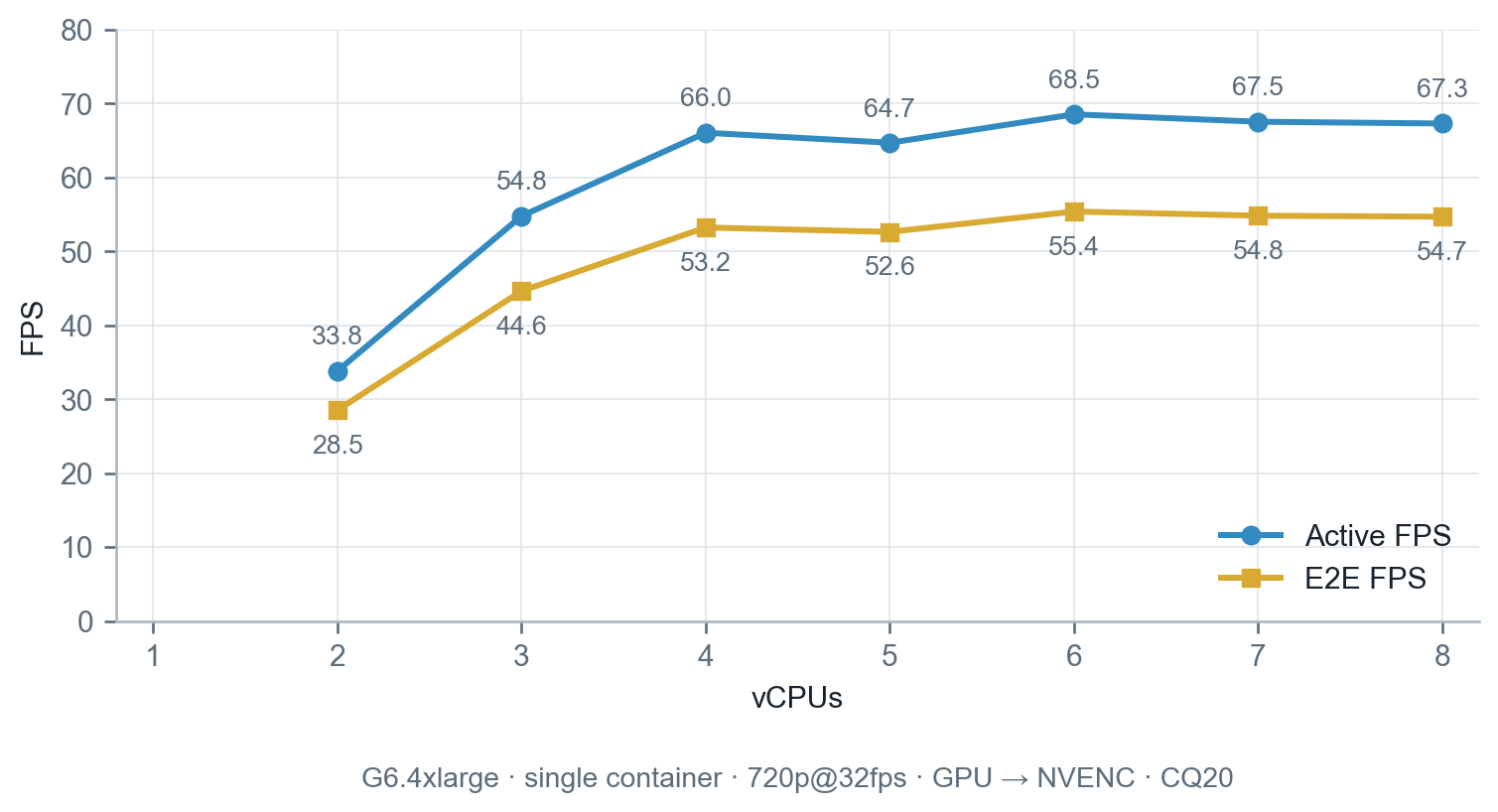}
\caption{CPU scaling with one CS2 container on a G6.4xlarge. Throughput improves substantially from two to four vCPUs, then largely plateaus. E2E throughput follows the same pattern.}\label{fig:cpu-scaling-with-one-cs2-container-on-a-g6-4xlarge-throughput-improves-substantially-from-two-to-four-vcpus-then-largely-plateaus-e2e-throughput-follows-the-same-pattern}
\end{figure}

Game startup. Restarting the game for every clip adds substantial overhead. In the illustrated round, the ten launch-to-capture intervals total approximately 250 seconds, compared with 71 seconds spent capturing frames. These intervals include loading the game, loading the demo and moving to the requested starting point.

\begin{figure}[htbp]\centering\includegraphics[width=\linewidth,height=.78\textheight,keepaspectratio]{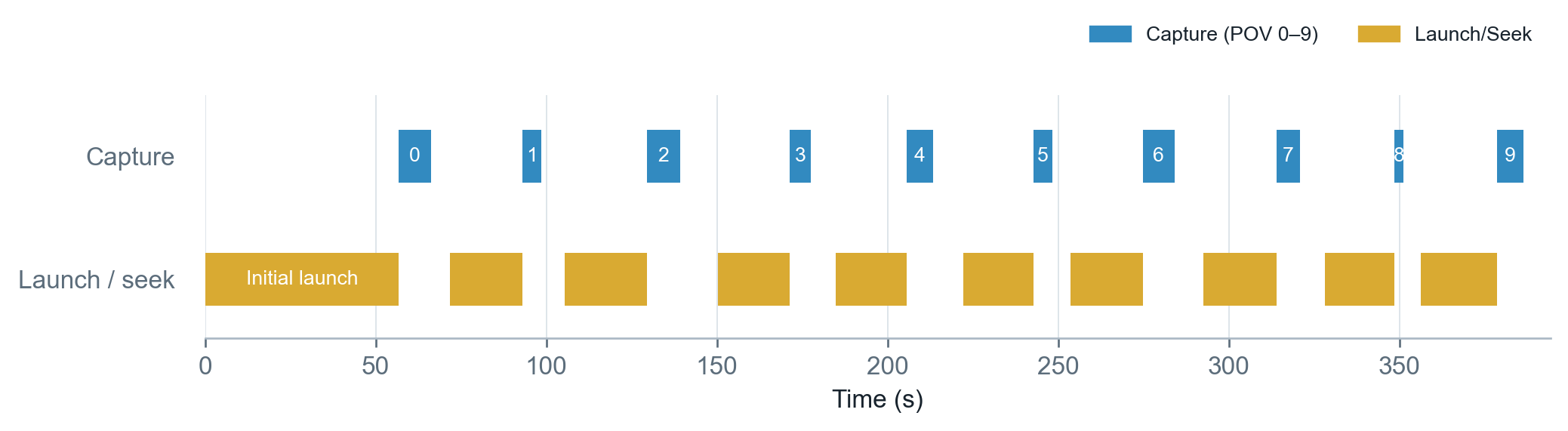}
\caption{Baseline capture of ten player views from one round using CPU-to-NVENC capture. Repeated game launches take substantially more time than recording the clips. Blue shows capture; yellow shows launch and seek-to-capture intervals.}\label{fig:baseline-capture-of-ten-player-views-from-one-round-using-cpu-to-nvenc-capture-repeated-game-launches-take-substantially-more-time-than-recording-the-clips-blue-shows-capture-yellow-shows-launch-and-seek-to-capture-intervals}
\end{figure}

\subsubsection{Optimizations}\label{sec:optimizations}

\textbf{Sequential clip capture.} CS Demo Manager can record a sequence of clips while keeping the game running. We use this to avoid restarting CS2 between ordinary clips. The game still needs to move to each clip's starting point. We retain fresh processes where required to avoid the final-round playback failures described in the gameplay-capture appendix.

\begin{figure}[htbp]\centering\includegraphics[width=\linewidth,height=.78\textheight,keepaspectratio]{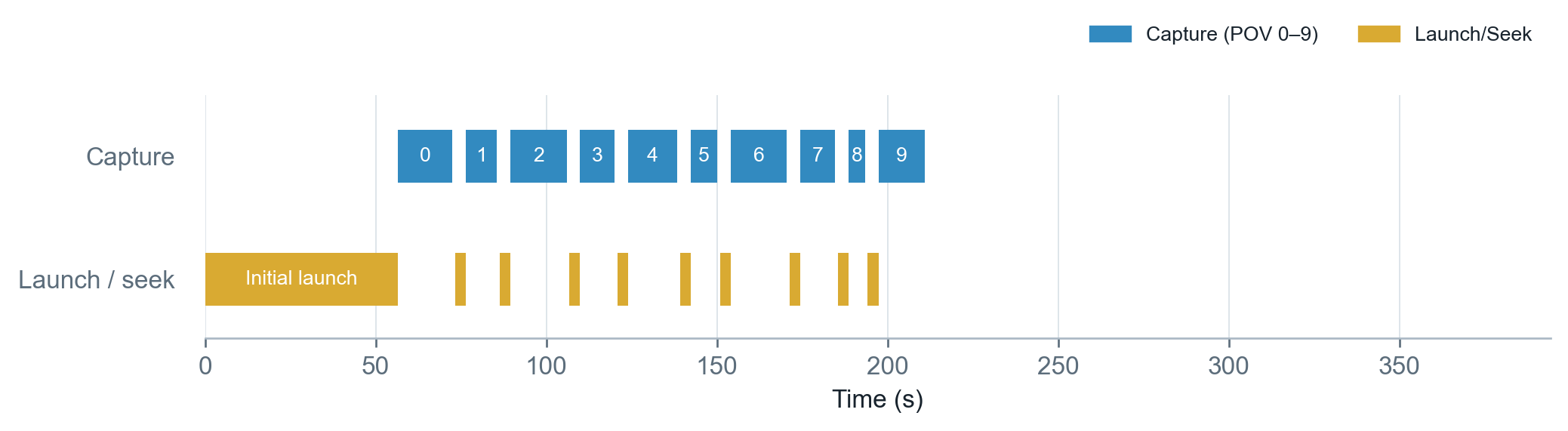}
\caption{CS Demo Manager records the ten player views while keeping the game running. The nine repeated launches disappear, leaving one initial launch and shorter gaps between clips. This run also uses direct NVENC capture, so the total timing difference does not isolate scheduling alone.}\label{fig:cs-demo-manager-records-the-ten-player-views-while-keeping-the-game-running-the-nine-repeated-launches-disappear-leaving-one-initial-launch-and-shorter-gaps-between-clips-this-run-also-uses-direct-nvenc-capture-so-the-total-timing-difference-does-not-isolate-scheduling-alone}
\end{figure}

\textbf{Direct NVENC capture.} The baseline copies rendered frames to CPU memory before encoding them. Our Vulkan capture layer instead passes frames to NVENC on the GPU, avoiding the raw-frame transfer through CPU memory. Combined with sequential clip capture, this raises E2E throughput from 32.7 to 55.7 FPS. Because capture and encoding overlap differently between these implementations, their active FPS values are not directly equivalent measures of total work.

\textbf{Concurrent game instances.} We use Docker containers to run multiple isolated CS2 instances on the same machine. This allows several instances to share the available CPU and GPU capacity. The useful container count depends on the game build, rendering settings and available GPU memory.

In the separate historical container sweep below, throughput peaks at five containers. Adding more containers reduces performance, showing that concurrency must be measured rather than increased indefinitely.

\begin{figure}[htbp]\centering\includegraphics[width=\linewidth,height=.78\textheight,keepaspectratio]{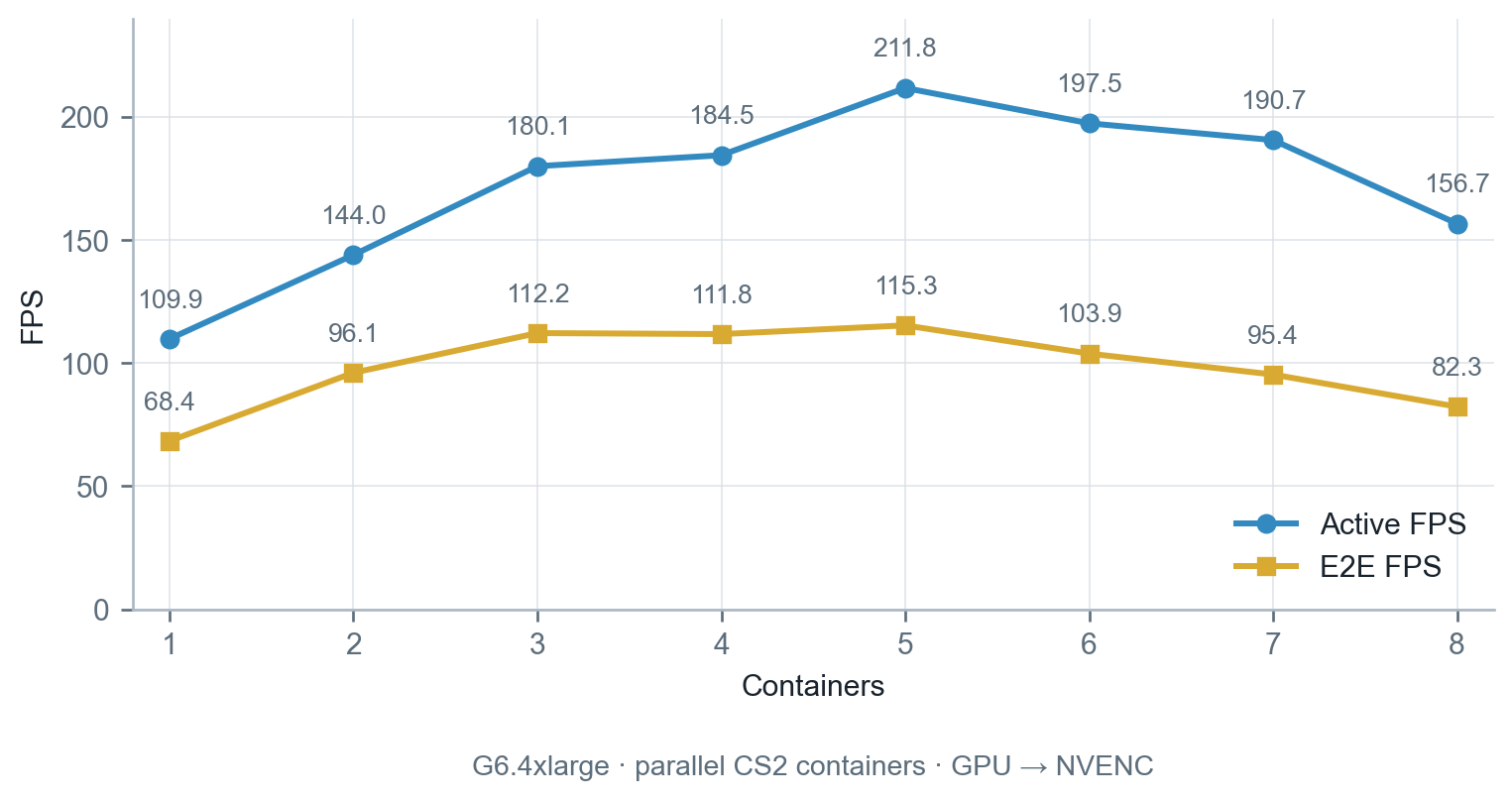}
\caption{Historical container-count sweep on G6.4xlarge. Five containers achieve the highest measured throughput: 211.8 active FPS and 115.4 E2E FPS. Throughput falls at higher counts. This sweep uses a different configuration from the final pipeline comparison below.}\label{fig:historical-container-count-sweep-on-g6-4xlarge-five-containers-achieve-the-highest-measured-throughput-211-8-active-fps-and-115-4-e2e-fps-throughput-falls-at-higher-counts-this-sweep-uses-a-different-configuration-from-the-final-pipeline-comparison-below}
\end{figure}

\subsubsection{Combined results}\label{sec:combined-results}

Combining direct NVENC capture, sequential playback and five concurrent containers reaches 178.2 E2E FPS on the full workload, compared with 32.7 FPS for the CPU-encoding baseline. The configurations change capture, scheduling and concurrency together, so this measures the combined improvement rather than the independent contribution of each change.

The full-run profiles show how concurrent workers shorten the total processing time. They also reveal remaining pauses when workers finish one demo and prepare the next.

\begin{figure}[htbp]\centering\includegraphics[width=\linewidth,height=.78\textheight,keepaspectratio]{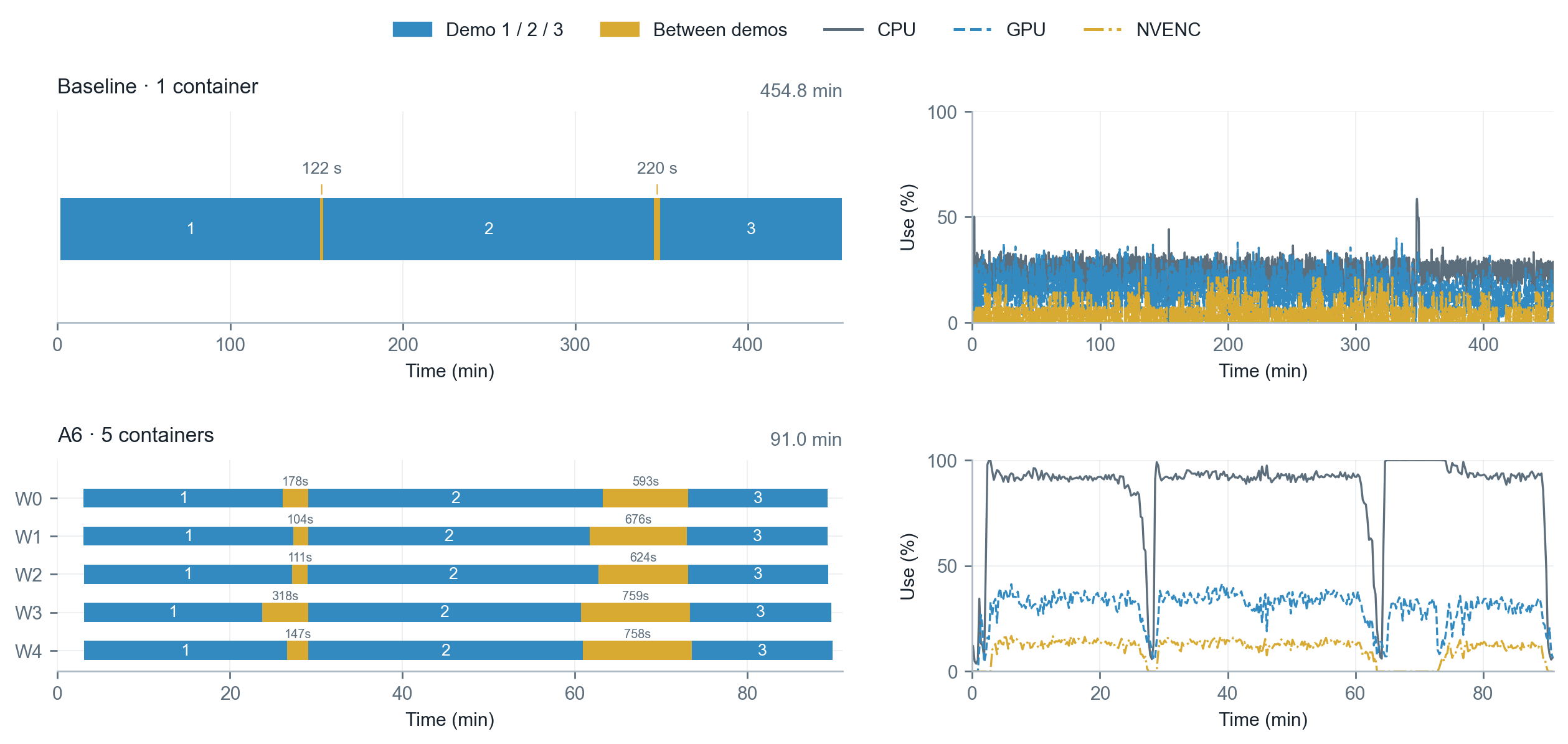}
\caption{Full-run profiles for per-clip CPU-to-NVENC capture on G6.4xlarge and five-container A6 on G6e.4xlarge. Yellow spans the last captured frame of one demo to the first captured frame of the next. Concurrent workers finish the workload sooner, but pauses between demos remain. The right panels show CPU, GPU and NVENC utilization. These two runs use different hardware.}\label{fig:full-run-profiles-for-per-clip-cpu-to-nvenc-capture-on-g6-4xlarge-and-five-container-a6-on-g6e-4xlarge-yellow-spans-the-last-captured-frame-of-one-demo-to-the-first-captured-frame-of-the-next-concurrent-workers-finish-the-workload-sooner-but-pauses-between-demos-remain-the-right-panels-show-cpu-gpu-and-nvenc-utilization-these-two-runs-use-different-hardware}
\end{figure}

\begin{figure}[htbp]\centering\includegraphics[width=\linewidth,height=.78\textheight,keepaspectratio]{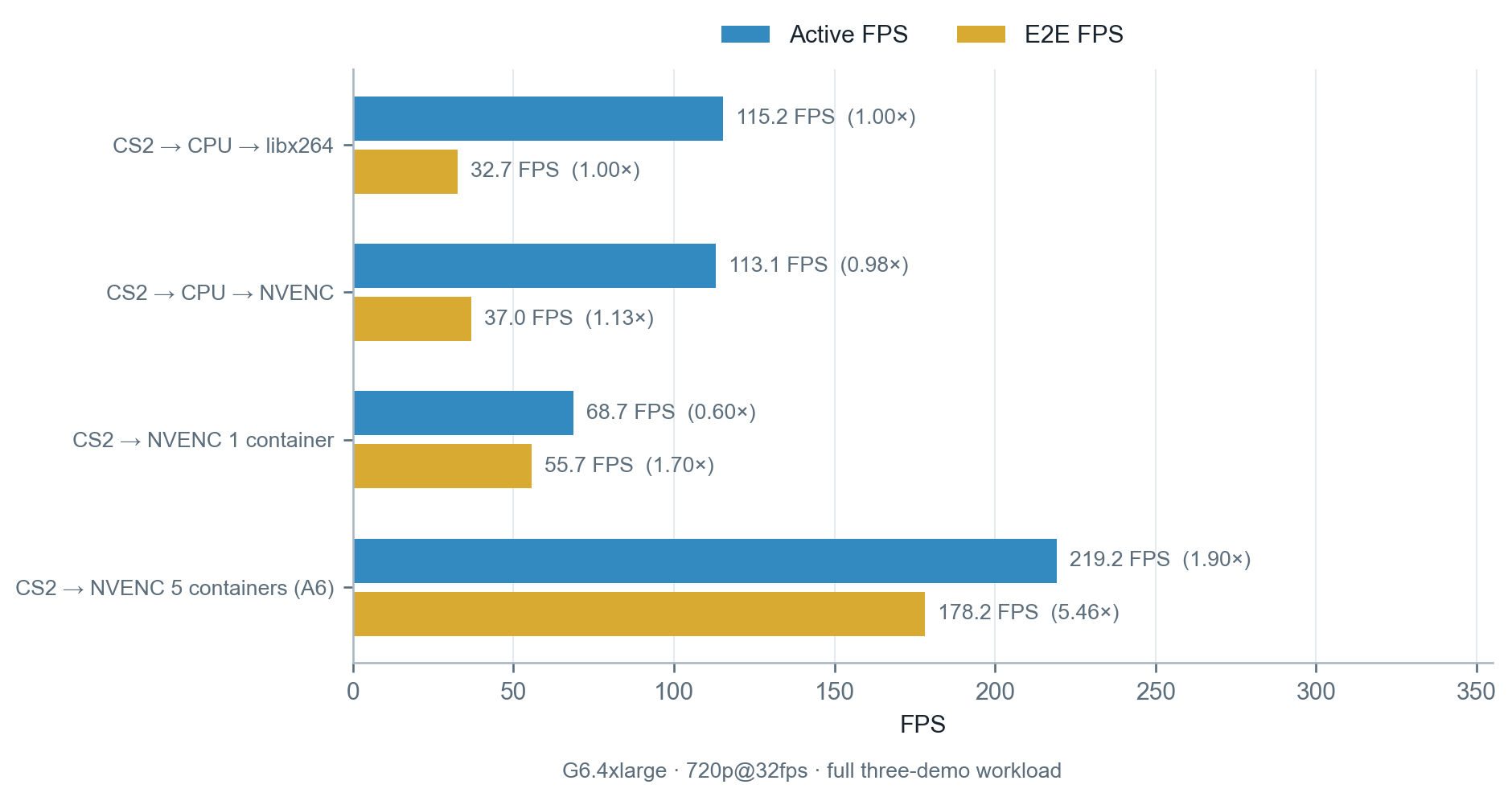}
\caption{Capture and rendering pipeline comparison on G6.4xlarge using the full three-demo workload. E2E throughput increases from 32.7 FPS with CPU encoding to 178.2 FPS with direct NVENC, sequential playback and five containers—a 5.46× improvement. Each multiplier compares the corresponding throughput with the first configuration.}\label{fig:capture-and-rendering-pipeline-comparison-on-g6-4xlarge-using-the-full-three-demo-workload-e2e-throughput-increases-from-32-7-fps-with-cpu-encoding-to-178-2-fps-with-direct-nvenc-sequential-playback-and-five-containers-a-5-46-improvement-each-multiplier-compares-the-corresponding-throughput-with-the-first-configuration}
\end{figure}

\subsubsection{Fleet instance selection}\label{sec:fleet-instance-selection}

We benchmark the A6 rendering pipeline across five AWS GPU instance configurations. We select instances by compute cost per rendered POV-hour, rather than throughput alone.

G6.4xlarge provides the lowest On-Demand cost among the tested configurations, at approximately USD 0.239 per POV-hour. Although larger GPUs render faster, their higher hourly prices outweigh the throughput gains. For example, G7e.8xlarge achieves 379.8 E2E FPS, compared with 177.4 FPS on G6.4xlarge, but costs approximately USD 0.444 per POV-hour.

\begin{table}[htbp]\centering\small
\caption{A6 hardware comparison on the same three-demo workload. Linux prices, us-east-1, 16 November 2026; Spot prices are medians across quoted zones.}\label{tab:a6-hardware-comparison-on-the-same-three-demo-workload-linux-prices-us-east-1-16-november-2026-spot-prices-are-medians-across-quoted-zones}
\setlength{\tabcolsep}{3pt}\renewcommand{\arraystretch}{1.08}
\begin{tabular}{@{}>{\RaggedRight\arraybackslash}p{\dimexpr0.30000\linewidth-7.20000pt\relax}>{\RaggedRight\arraybackslash}p{\dimexpr0.20000\linewidth-4.80000pt\relax}>{\RaggedRight\arraybackslash}p{\dimexpr0.18000\linewidth-4.32000pt\relax}>{\RaggedRight\arraybackslash}p{\dimexpr0.16000\linewidth-3.84000pt\relax}>{\RaggedRight\arraybackslash}p{\dimexpr0.16000\linewidth-3.84000pt\relax}@{}}
\toprule
Instance & Containers & E2E FPS & On-Demand USD/POV-hour & Spot USD/POV-hour \\
\midrule
G4dn.4xlarge & 3 & 123.8 & 0.311 & 0.116 \\
G6.4xlarge & 5 & 177.4 & 0.239 & 0.190 \\
G6e.4xlarge & 5 & 184.6 & 0.521 & 0.288 \\
G6e.8xlarge & 10 & 258.4 & 0.561 & 0.204 \\
G7e.8xlarge & 10 & 379.8 & 0.444 & 0.205 \\
\bottomrule
\end{tabular}
\end{table}

Spot pricing changes the ranking: G4dn.4xlarge is cheapest in the recorded price snapshot. However, we experienced frequent Spot instance terminations, which interrupt rendering and require work to be repeated. Given our limited CPU budget and these interruptions, we select On-Demand G6.4xlarge instances as the best fit for our fleet.

At the measured throughput, rendering 25,000 POV-hours would cost approximately USD 6,000 in compute, excluding storage, data transfer, failed jobs and repeated renders.

\begin{figure}[htbp]\centering\includegraphics[width=\linewidth,height=.78\textheight,keepaspectratio]{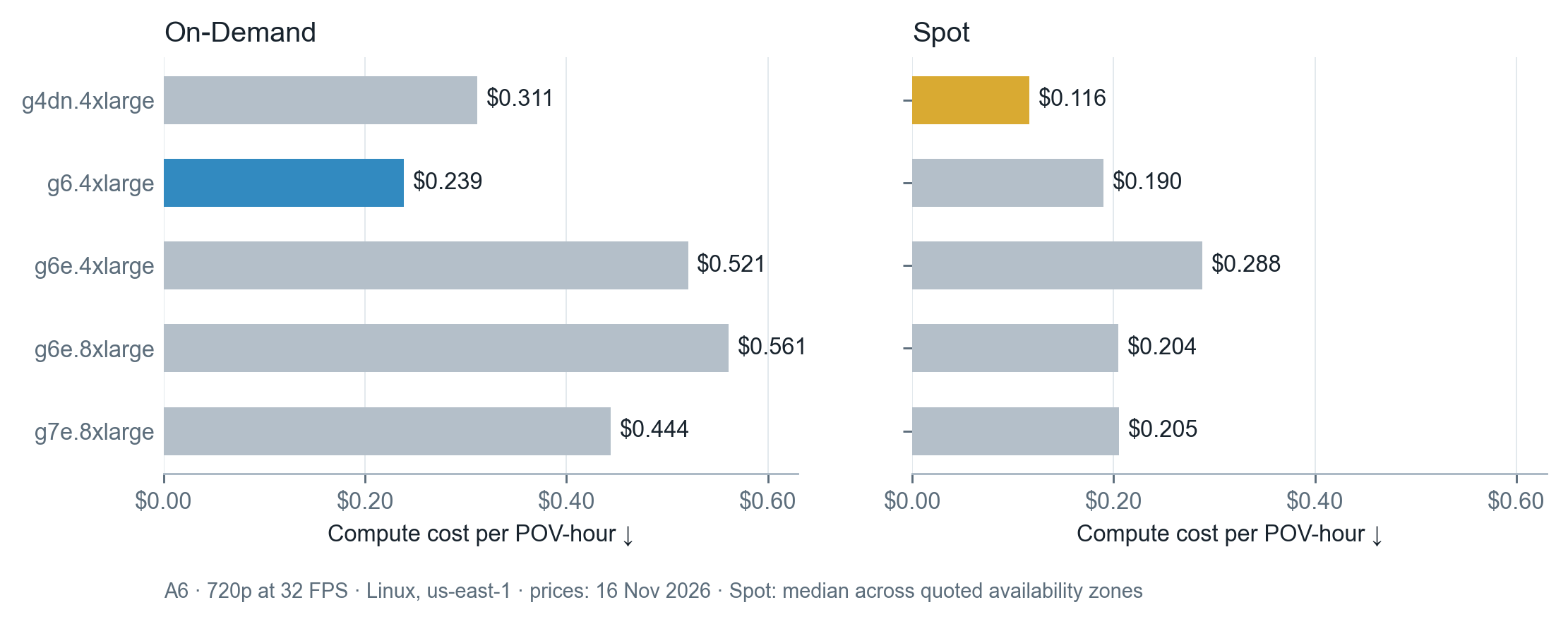}
\caption{Compute cost per rendered POV-hour using measured A6 throughput. G6.4xlarge is cheapest at the recorded On-Demand prices, while G4dn.4xlarge is cheapest at the recorded Spot prices. Lower is better.}\label{fig:compute-cost-per-rendered-pov-hour-using-measured-a6-throughput-g6-4xlarge-is-cheapest-at-the-recorded-on-demand-prices-while-g4dn-4xlarge-is-cheapest-at-the-recorded-spot-prices-lower-is-better}
\end{figure}

\subsection{Rendering Fleet Set-up}\label{sec:rendering-fleet-set-up}

We use a staged pipeline to process demos, render clips, verify recordings and package the dataset. SkyPilot \citep{manuald831cd4fe1d1} launches the cloud instances, S3 stores inputs and outputs, SQS distributes jobs to workers, and DynamoDB tracks job status. Recording progress separately from the workers allows interrupted jobs to be retried without restarting the entire pipeline.

First, preprocessing workers parse each demo, identify clip boundaries, generate annotation tables and exclude invalid rounds. GPU workers then replay the selected clips and capture video and audio. Multiple CS2 containers run on each instance, processing clips sequentially within each container.

After rendering, verification workers fully decode the recordings, count frames and check alignment with the annotation tables. Failed clips exclude the corresponding round. We then generate bounding boxes and player-visibility annotations for the retained recordings and package the verified clips into per-match WebDataset shards.

Finally, we assign matches to train, validation and test splits and compute normalization statistics using only the training split. All rounds and player perspectives from a match remain in the same split.

The stages are pipelined across demos: preprocessing, rendering and verification can run concurrently on different inputs, rather than waiting for the entire collection to finish each stage. This means we can directly ingest demos and upload whenever any new shards are ready (rather than first rendering out all demos then uploading all rendered clips).

\section{Dataset Storage \& Schemas}\label{sec:dataset-storage-schemas}

\subsection{Video Codec, Compression \& Rendering Settings}\label{sec:video-codec-compression-rendering-settings}

Given the 25,000-hour scale of our dataset, we must use compression. Our goal is to minimize storage while preserving enough detail for long-distance player identification. Additionally, to improve throughput we want to minimize VRAM usage so we can fit the maximum number of concurrent CS2 containers within the G6 24GB VRAM budget, which can be done by varying the game rendering settings.

\begin{figure}[htbp]\centering\includegraphics[width=\linewidth,height=.78\textheight,keepaspectratio]{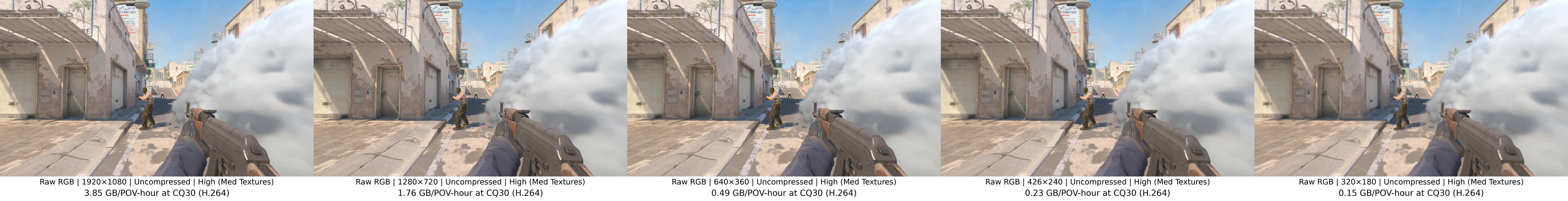}
\caption{Resolution sweep using uncompressed RGB captures.}\label{fig:resolution-sweep-using-uncompressed-rgb-captures}
\end{figure}

\begin{figure}[htbp]\centering\includegraphics[width=\linewidth,height=.78\textheight,keepaspectratio]{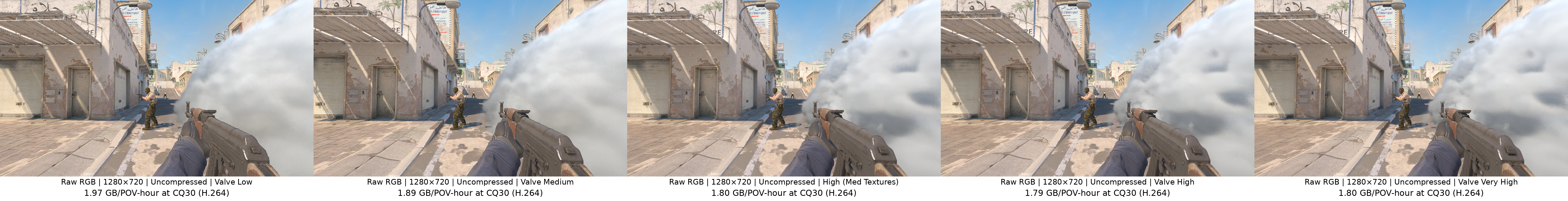}
\caption{Game rendering settings compared using uncompressed RGB captures.}\label{fig:game-rendering-settings-compared-using-uncompressed-rgb-captures}
\end{figure}

\begin{figure}[htbp]\centering\includegraphics[width=\linewidth,height=.78\textheight,keepaspectratio]{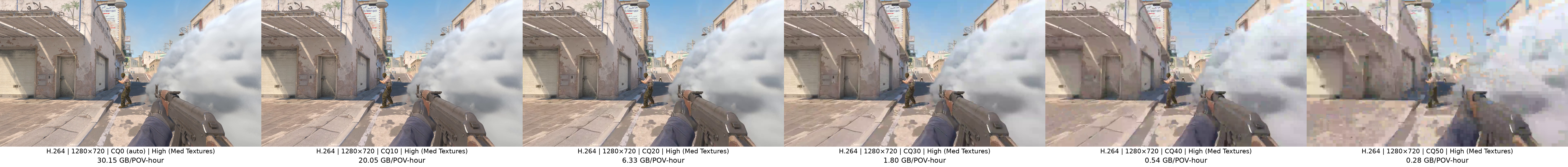}
\caption{H.264 encoding quality (CQ) sweep.}\label{fig:h-264-encoding-quality-cq-sweep}
\end{figure}

We evaluate compression using a scene with rapid player movement, distant enemies and smoke particles. We compare \hyperref[fig:resolution-sweep-using-uncompressed-rgb-captures]{resolutions} (Figure~\ref{fig:resolution-sweep-using-uncompressed-rgb-captures}), \hyperref[fig:game-rendering-settings-compared-using-uncompressed-rgb-captures]{rendering settings} (Figure~\ref{fig:game-rendering-settings-compared-using-uncompressed-rgb-captures}) and \hyperref[fig:h-264-encoding-quality-cq-sweep]{encoding quality (CQ)} (Figure~\ref{fig:h-264-encoding-quality-cq-sweep}).

We use 720p, as it preserves far-away enemy details clearly while minimizing storage requirements.

We use NVIDIA Encoders (NVENC) with P5, yuv420p, CQ30, variable bitrate (VBR). Although CQ30 leads to compression artifacts, it enables us to still see far away enemies in high-density scenarios.

We use the H.264 codec, given it is a well-supported standard. From qualitative performance against HEVC, it also surprisingly performs similarly with slightly better storage compression (although more thorough benchmarking is likely required).

We use Valve High settings with Medium textures, the highest tested configuration that supports five concurrent rendering containers on a G6.4xlarge instance. In our controlled scene, High and Very High produce smaller files at CQ30 than Low and Medium. We hypothesize that FSR upscaling at the lower presets introduces temporal artifacts that are harder to compress. Additionally, MSAA 4x (present in High and above) removes harsh aliasing lines that otherwise make it harder to identify players.

\begin{figure}[htbp]\centering\includegraphics[width=\linewidth,height=.78\textheight,keepaspectratio]{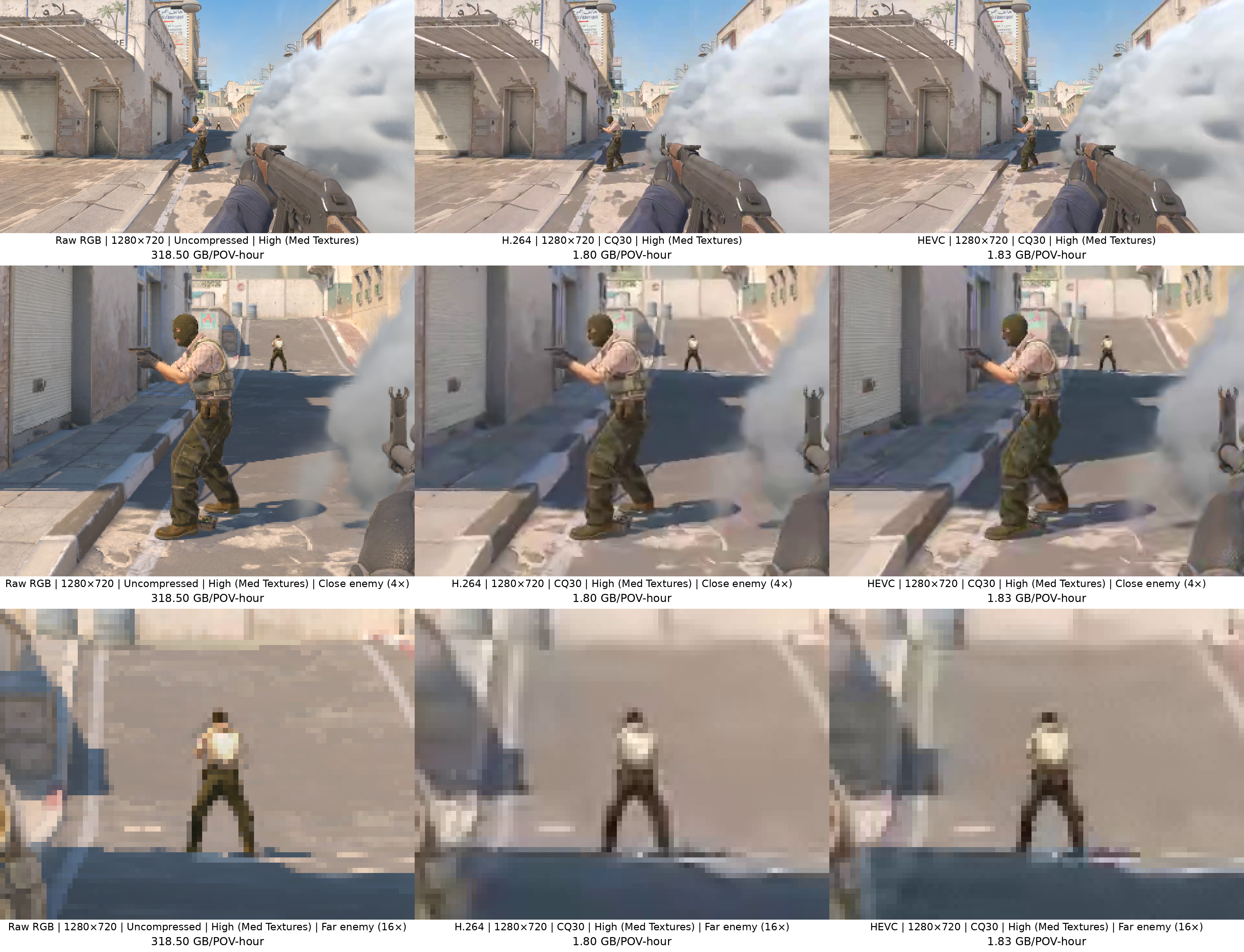}
\caption{Uncompressed RGB, H.264 and HEVC at CQ30, with enlarged views of nearby and distant players.}\label{fig:uncompressed-rgb-h-264-and-hevc-at-cq30-with-enlarged-views-of-nearby-and-distant-players}
\end{figure}

\begin{table}[htbp]\centering\small
\caption{Render settings}\label{tab:render-settings}
\setlength{\tabcolsep}{3pt}\renewcommand{\arraystretch}{1.08}
\begin{tabular}{@{}>{\RaggedRight\arraybackslash}p{\dimexpr0.34000\linewidth-6.12000pt\relax}>{\RaggedRight\arraybackslash}p{\dimexpr0.23000\linewidth-4.14000pt\relax}>{\RaggedRight\arraybackslash}p{\dimexpr0.18000\linewidth-3.24000pt\relax}>{\RaggedRight\arraybackslash}p{\dimexpr0.25000\linewidth-4.50000pt\relax}@{}}
\toprule
Rendering preset & Texture detail & Anti-aliasing & GB/POV-hour at CQ30 (H.264) \\
\midrule
Valve Low & Low & None & 1.97 \\
Valve Medium & Medium & 2× MSAA & 1.89 \\
\textbf{Valve High (Medium textures)} & \textbf{Medium} & 4× MSAA & 1.80 \\
Valve High & High & 4× MSAA & 1.79 \\
Valve Very High & High & 8× MSAA & 1.80 \\
\bottomrule
\end{tabular}
\end{table}

\subsection{WebDataset Shards}\label{sec:webdataset-shards}

We release our dataset in WebDataset format. This has the benefit of potentially faster downloads (fewer GET requests for small files) and is less likely to saturate inode limits on typical cluster file systems.

We package each match into shards of five rounds (\textasciitilde1--1.5 GB each). We opt to store match rounds together rather than shuffling rounds across matches due to our pipeline design. We group clips by round rather than by player, to enable faster synchronized, multi-view data loading.

We provide a data loader that shuffles shard order and buffers samples for on-the-fly shuffling, improving sample mixing during training.

\subsection{Dataset Schemas}\label{sec:dataset-schemas}

We organize the dataset by map and match. Each release provides metadata tables, train/validation/test splits and normalization statistics computed from training matches only. WebDataset shards contain complete rounds, with video, audio, actions, states and clip metadata for each player. Depth and masks are stored in separate companion shards (e.g., \texttt{000000.masks.tar} and \texttt{000000.depth.tar}) where available, allowing video-only loaders to avoid unnecessary downloads.

\begin{figure}[htbp]\centering\includegraphics[width=\linewidth,height=.78\textheight,keepaspectratio]{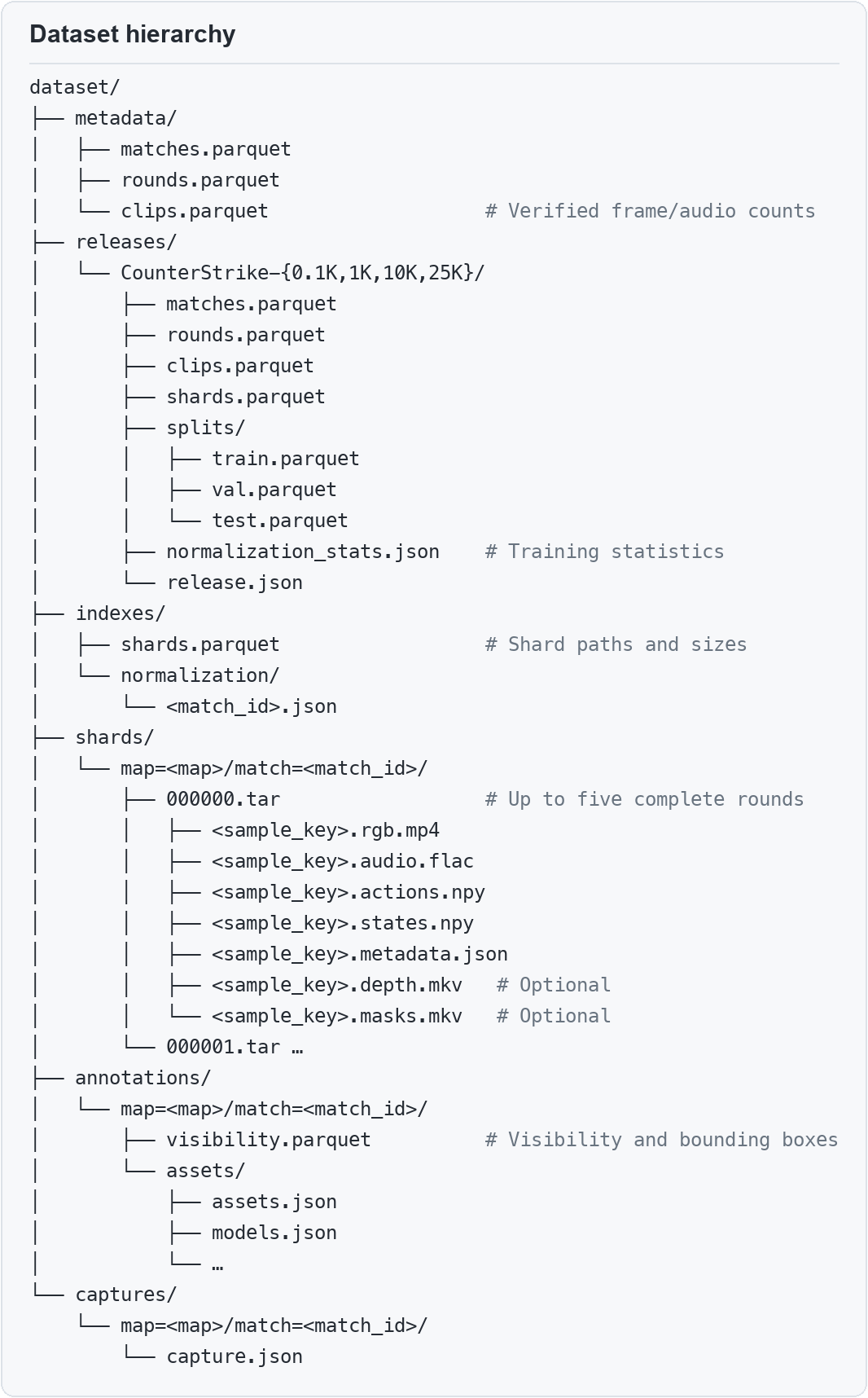}
\caption{Dataset directory structure. Internal capture working files are omitted.}\label{fig:dataset-directory-structure-internal-capture-working-files-are-omitted}
\end{figure}

Match IDs use the first ten characters of the demo's SHA256 hash. Each clip uses the sample key \texttt{match\_\textless{}match\_id\textgreater{}\_\_r\textless{}round\_idx:03d\textgreater{}\_p\textless{}pov\_idx:02d\textgreater{}}.

The following schemas describe the match-level action, state and event tables. Actions and states contain per-tick player observations; events are sparse records with null values for fields that do not apply. These Parquet tables support filtering gameplay without downloading the videos.

\begin{figure}[htbp]\centering\includegraphics[width=\linewidth,height=.78\textheight,keepaspectratio]{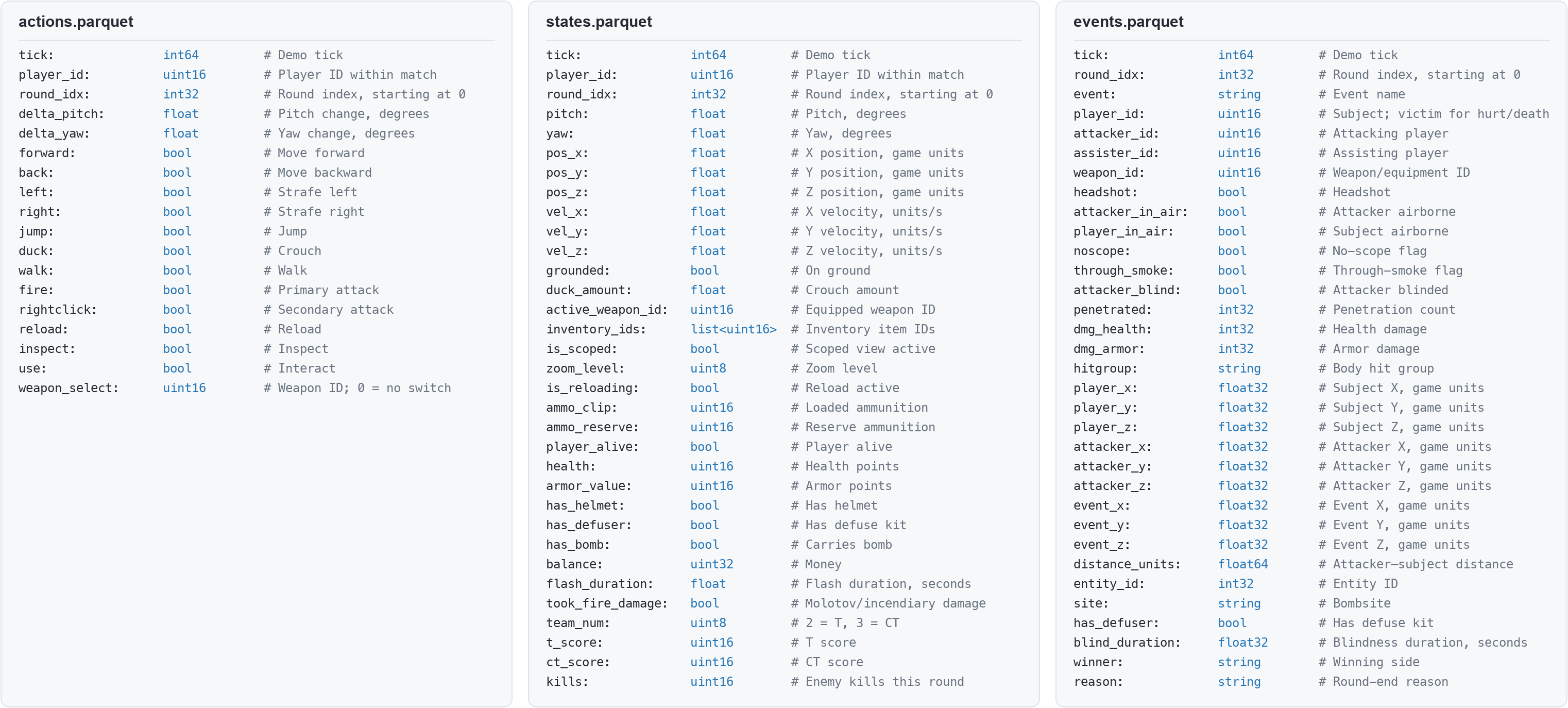}
\caption{Match-level Parquet schemas for actions, states and events. Positions use game units, angles use degrees and durations use seconds.}\label{fig:match-level-parquet-schemas-for-actions-states-and-events-positions-use-game-units-angles-use-degrees-and-durations-use-seconds}
\end{figure}

Each clip also contains frame-aligned actions and states as structured NumPy arrays, with one row per decoded video frame. Player and round identities are stored in the clip metadata. The action array packs the twelve button flags into a \texttt{uint16}, in this order: forward, back, left, right, jump, duck, walk, fire, rightclick, reload, inspect and use. State arrays store inventory IDs in sixteen slots.

At 32 FPS, states are sampled at the frame's demo tick. Actions combine button presses and sum mouse movements over the following two ticks, as described in Appendix B.2. Missing Parquet values are null; NumPy arrays use NaN for floats and the maximum representable value for unsigned integers. Boolean fields use 0 or 1, with 255 for unknown values. Empty inventory slots are zero.

\section{Releases}\label{sec:releases}

\subsection{CounterStrike-1K}\label{sec:counterstrike-1k}

We released \href{https://huggingface.co/datasets/ArnieRamesh/CounterStrike-1K}{CounterStrike-1K on Hugging Face} in early May 2026, after sharing progress publicly on Twitter from February 2026. The original release contained 1,490 hours of gameplay across 7 maps.

Our experience training imitation learning and world models informed several improvements: depth, segmentation masks and camera and pose annotations for selected subsets, alongside revised action and state tables to simplify data loading.

We also created CounterStrike-10K, a single-map collection designed to support larger-scale imitation learning experiments.

\subsection{Related datasets}\label{sec:related-datasets}

Here we elaborate the QA issues detailed in Section~\ref{sec:counterstrike-works}. We downloaded and audited the OpenCS2 dataset using our automated QA, which flagged the failures in Table~\ref{tab:qa-issues-detected-in-opencs2-hours-affected-is-based-on-round-exclusion-one-round-had-both-failures-160-29-1-188-unique-rounds}. In particular, a quick analysis was able to find issues with 37.33 hours from their 2,974-hour release, representing \textasciitilde1.26\% of their dataset.

\begin{table}[htbp]\centering\small
\caption{QA issues detected in OpenCS2. Hours affected is based on round exclusion; one round had both failures (160 + 29 - 1 = 188 unique rounds).}\label{tab:qa-issues-detected-in-opencs2-hours-affected-is-based-on-round-exclusion-one-round-had-both-failures-160-29-1-188-unique-rounds}
\setlength{\tabcolsep}{3pt}\renewcommand{\arraystretch}{1.08}
\begin{tabular}{@{}>{\RaggedRight\arraybackslash}p{\dimexpr0.48000\linewidth-5.76000pt\relax}>{\RaggedRight\arraybackslash}p{\dimexpr0.24000\linewidth-2.88000pt\relax}>{\RaggedRight\arraybackslash}p{\dimexpr0.28000\linewidth-3.36000pt\relax}@{}}
\toprule
Failure & Rounds affected & Hours affected \\
\midrule
Victory screen present & 160 & 31.44 \\
Player disconnects & 29 & 5.89 \\
Total failures & 188 & 37.33 \\
\bottomrule
\end{tabular}
\end{table}

\begin{figure}[htbp]\centering\includegraphics[width=\linewidth,height=.78\textheight,keepaspectratio]{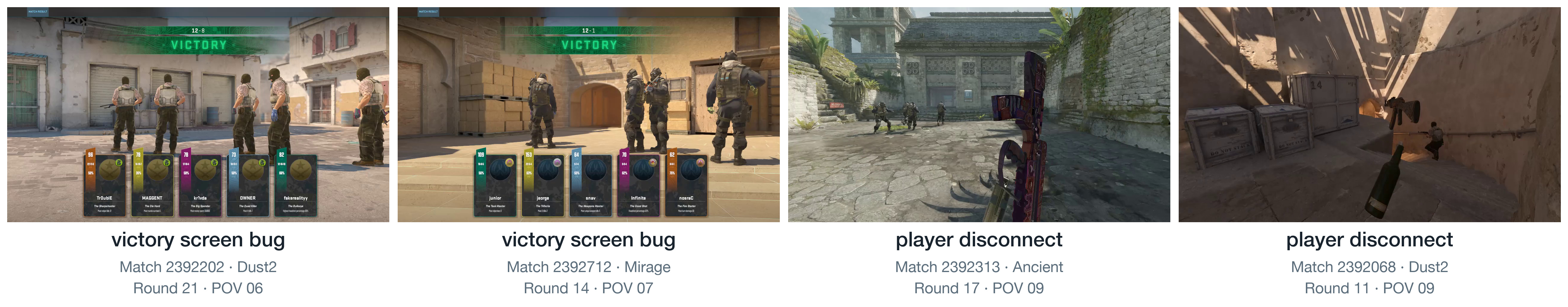}
\caption{QA issues found in OpenCS2}\label{fig:qa-issues-found-in-opencs2}
\end{figure}

Other limitations we noticed were the lack of post-round victory clips. Players typically pick up dropped weapons after winning the round, which can be crucial for winning the following round.

\subsection{Dataset composition}\label{sec:dataset-composition}

\begin{figure}[htbp]\centering\includegraphics[width=\linewidth,height=.78\textheight,keepaspectratio]{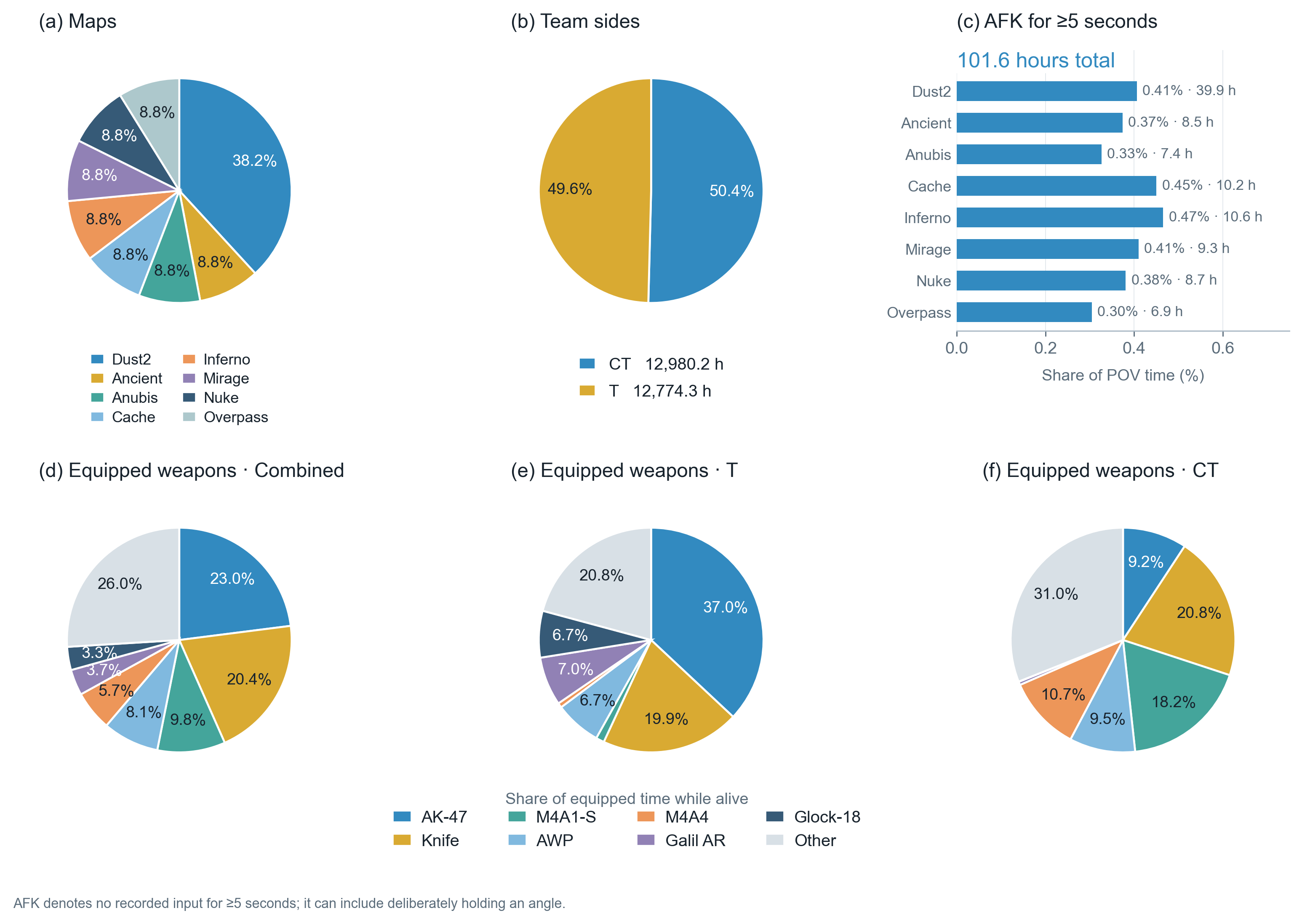}
\caption{Dataset composition across maps, team sides, equipped weapons and inactivity periods.}\label{fig:dataset-composition-across-maps-team-sides-equipped-weapons-and-inactivity-periods}
\end{figure}

Figure~\ref{fig:dataset-composition-across-maps-team-sides-equipped-weapons-and-inactivity-periods} summarizes the dataset's distribution across maps and team sides, commonly equipped weapons, and periods of inactivity lasting at least five seconds.

\section{Additional experiment visualizations}\label{sec:additional-experiment-visualizations}

\subsection{Multi-view MIRA rollout}\label{sec:multi-view-mira-rollout}

\begin{figure}[htbp]\centering\includegraphics[width=\linewidth,height=.78\textheight,keepaspectratio]{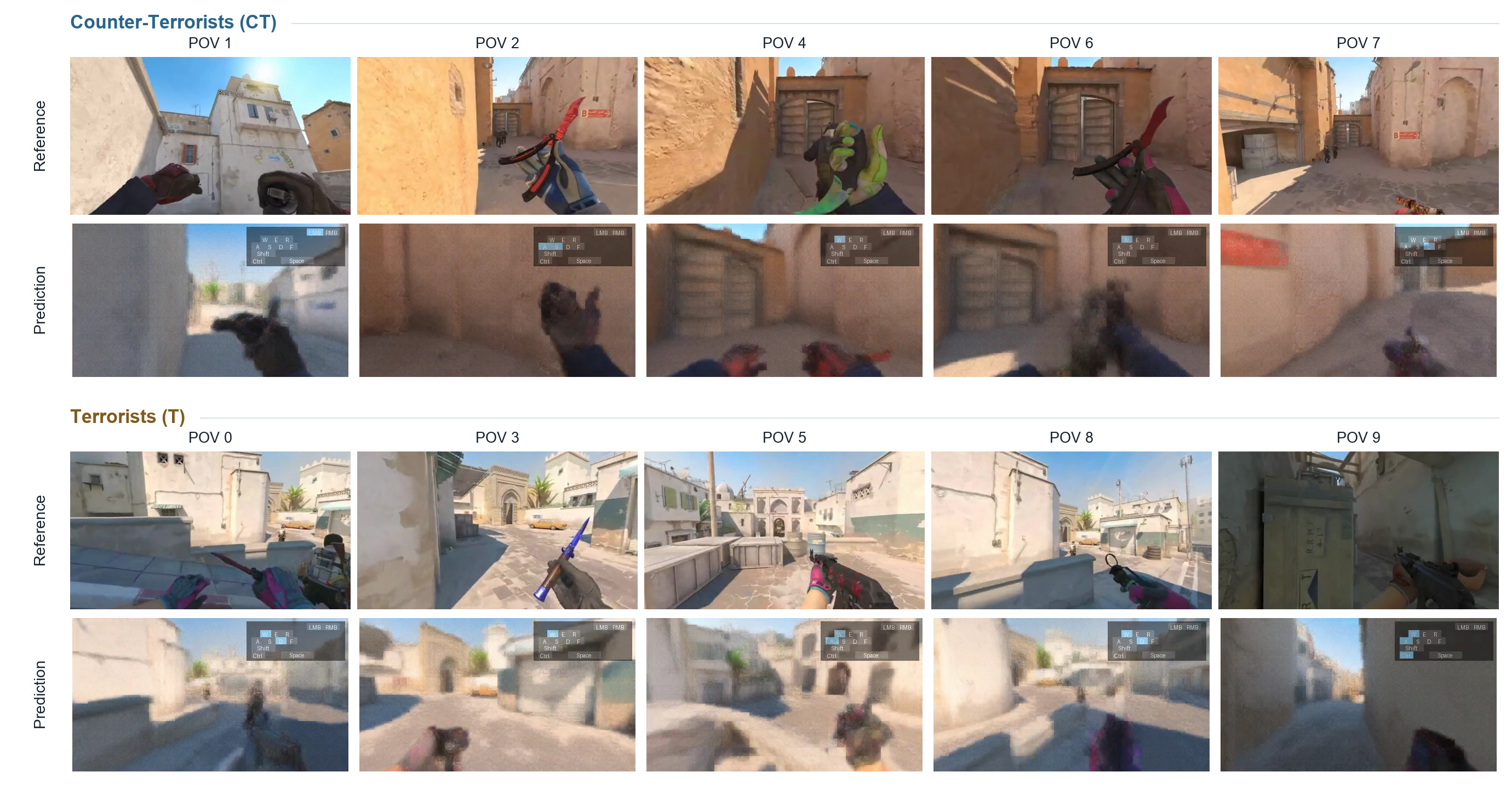}
\caption{Ten-player MIRA rollout after two seconds of generation. Within each team group, reference frames appear above predictions, with CT above T. This example comes from a separate multi-view run; the motion-error table reports the single-view experiment.}\label{fig:ten-player-mira-rollout-after-two-seconds-of-generation-within-each-team-group-reference-frames-appear-above-predictions-with-ct-above-t-this-example-comes-from-a-separate-multi-view-run-the-motion-error-table-reports-the-single-view-experiment}
\end{figure}

\subsection{Full OpenP2P rollout}\label{sec:full-openp2p-rollout}

\begin{figure}[htbp]\centering\includegraphics[width=\linewidth,height=.78\textheight,keepaspectratio]{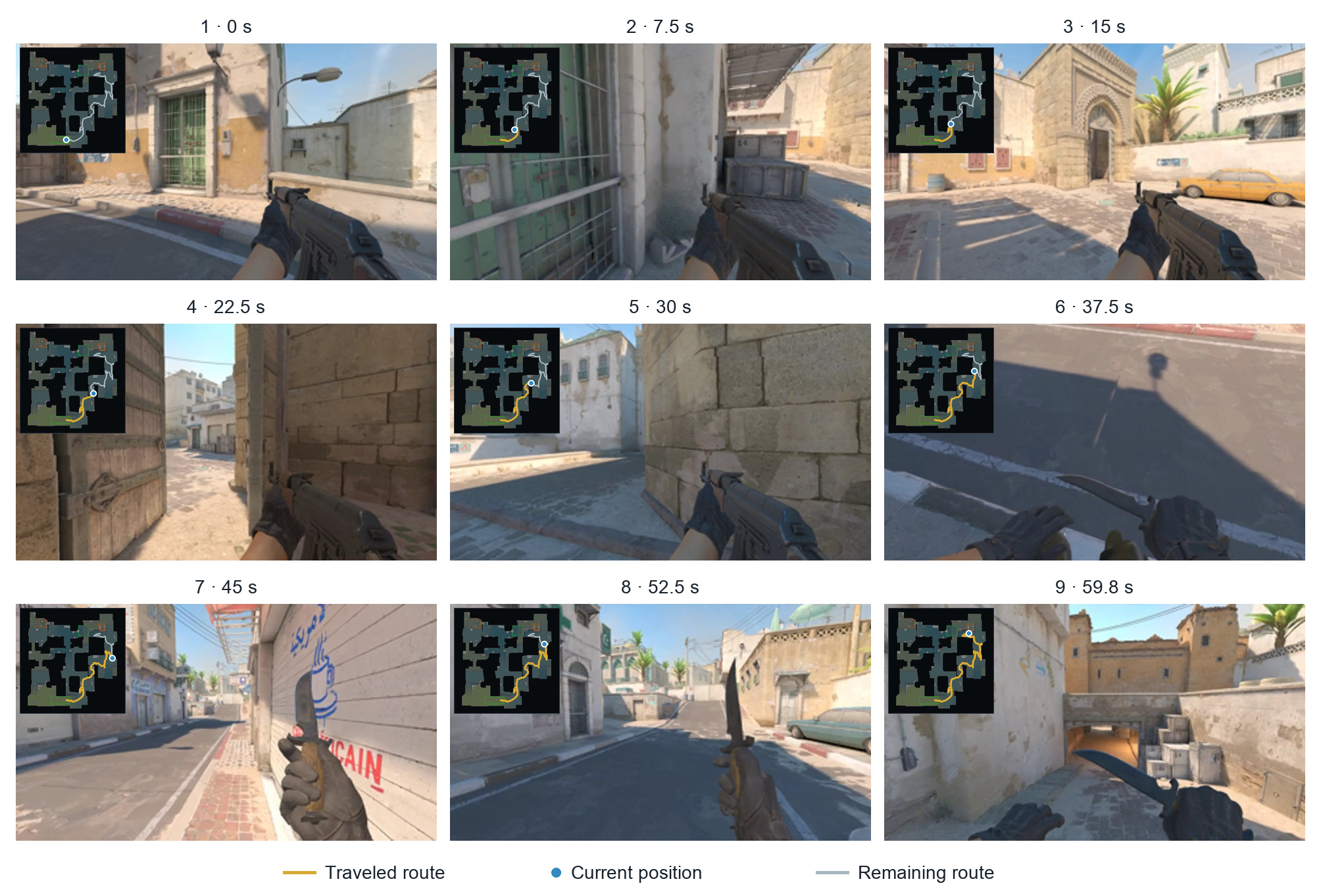}
\caption{Nine chronological frames from an OpenP2P rollout on Dust2. Each minimap shows the traveled route in gold, the current position in blue and the remaining route in grey. The minimap is included for inspection and is not provided to the policy.}\label{fig:nine-chronological-frames-from-an-openp2p-rollout-on-dust2-each-minimap-shows-the-traveled-route-in-gold-the-current-position-in-blue-and-the-remaining-route-in-grey-the-minimap-is-included-for-inspection-and-is-not-provided-to-the-policy}
\end{figure}

\end{document}